\documentclass[10pt,twocolumn,letterpaper]{article}

\usepackage[pagenumbers]{cvpr}

\usepackage{colortbl}

\usepackage{booktabs}
\usepackage{amsmath,amssymb}
\usepackage{xspace}
\usepackage{graphicx}
\newcommand{\Af}{A}
\newcommand{\sole}{SOLE\xspace}
\newcommand{\setAll}{\textsc{All}\xspace}
\newcommand{\setHeld}{\textsc{Held-out}\xspace}
\newcommand{\setHard}{\textsc{Hard}\xspace}

\usepackage{placeins}

\usepackage{multirow}
\definecolor{oursrow}{RGB}{232,240,250}

\definecolor{cvprblue}{rgb}{0.21,0.49,0.74}
\usepackage[pagebackref,breaklinks,colorlinks,allcolors=cvprblue]{hyperref}
\hypersetup{pdftitle={SOLE Searching: Simulated Foot Drops for Perceptive Humanoid Locomotion},pdfauthor={Shivam Sood et al.}}

\graphicspath{{figs/}}

\title{SOLE Searching: Simulated Foot Drops for Perceptive Humanoid Locomotion}

\author{
Shivam Sood\textsuperscript{1,2,*}, Viswesh Nagaswamy Rajesh\textsuperscript{2}, Somnath Sendhil Kumar\textsuperscript{2},\\
Sangkyung Kwak\textsuperscript{2}, Jeric Lew\textsuperscript{1}, Srujan Deolasee\textsuperscript{2}, JungEun Kim\textsuperscript{2},\\
Chengyang He\textsuperscript{1}, Jonathan Huang\textsuperscript{2}, Guillaume Sartoretti\textsuperscript{1}\\[0.3em]
{\normalsize\url{https://genrobo.github.io/SOLE/}}
}

\newcommand{\oursNom}{95.0}
\newcommand{\oursHeld}{91.5}

\newcommand{\studNom}{84.1}
\newcommand{\teachNom}{89.6}
\newcommand{\teachHeld}{95.2}
\newcommand{\teachOursNom}{89.3}
\newcommand{\teachOursHeld}{85.0}

\newcommand{\oursFCHardMatched}{70.1}
\newcommand{\studFCHardMatched}{45.1}
\newcommand{\teachFCHardMatched}{58.6}
\newcommand{\oursFCHard}{74.7}
\newcommand{\studFCHard}{51.0}
\newcommand{\teachFCHard}{58.6}

\newcommand{\soleTwelveK}{89.1}

\begin{document}
\twocolumn[{%
\renewcommand\twocolumn[1][]{#1}%
\maketitle
\vspace{-2.2em}
\begin{center}
  \includegraphics[width=0.88\textwidth]{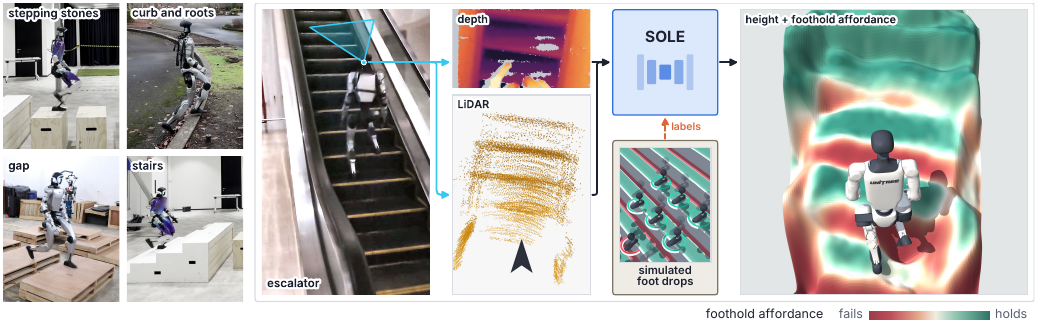}
  \captionof{figure}{%
  \textbf{A Unitree G1 with \sole crosses two wooden boxes, a gap between pallets and a stair, steps up a curb outdoors, and walks up a running escalator.}
  The depth image and the last second of LiDAR go into the \sole encoder, trained with labels from simulated foot drops (dashed), which predicts the terrain height (surface) and the foothold affordance (color) that its policy reads.}
  \label{fig:teaser}
\end{center}
\vspace{1.0em}
}]
\begingroup
\renewcommand{\thefootnote}{}
\footnotetext{\textsuperscript{1}Multi-Agent Robotic Motion Lab (MARMot), National University of Singapore.}
\footnotetext{\textsuperscript{2}General Robotics.}
\footnotetext{\textsuperscript{*}Corresponding author: \href{mailto:shivamsood@u.nus.edu}{\texttt{shivamsood@u.nus.edu}}}
\endgroup
\begin{abstract}
What should a legged robot's perception tell its policy about the terrain ahead? Most methods provide only geometric observations, leaving the policy to implicitly discover which footholds offer reliable support.
We show that simulation can predict which footholds will hold before a policy is trained.
We present \sole, where we drop the robot's foot and ankle across simulated terrain under random loads and pushes, and estimate, for every part of a terrain, the probability that the foot holds there, the foothold affordance.
We use these labels to supervise a small recurrent encoder that predicts the affordance and the terrain height from onboard LiDAR and depth.
In downstream reinforcement learning, the same labels steer locomotion toward higher-affordance footholds.
With \sole, the policy learns twice as fast as a policy trained on height maps alone.
Across 34 terrain types, our Unitree G1 policy achieves a 95\% success rate, compared to 89\% with height maps alone and 84\% for the current state-of-the-art baseline.
On the most challenging terrains, including stepping stones, beams, and pallet gaps, our policy achieves a 75\% success rate, compared to 47\% and 51\%, respectively.
It even outperforms the baseline's privileged teacher model, conditioned on the ground-truth terrain.
SOLE runs zero-shot on hardware in challenging and dynamic terrains, including walking up a moving escalator, using only onboard sensing.
\end{abstract}

\section{Introduction}
\label{sec:intro}
Legged robots can now walk over stairs, gaps, and stepping stones using onboard depth cameras and/or LiDAR~\cite{miki2022learning,cheng2024extreme,zhuang2024humanoid,zhang2026agile}.
Yet, learning to use this perception is still closely tied to training the downstream locomotion policy.
Common approaches first train a teacher policy with privileged terrain information, then distill it into a student with noisy sensor observations, often with additional terrain reconstruction supervision~\cite{agarwal2022legged,miki2022learning,cheng2024extreme,zhang2026agile}.
Other methods feed perception as an input to RL, and the policy learns which features to use and how, from the task reward alone~\cite{zhu2026hiking,ben2026gallant}.

In these approaches, a robot learns reliable footholds by trial and error: stepping on an unsuitable foothold may cause a fall, providing feedback for policy learning.
The perception module learns what features matter for foothold selection implicitly from the same experience.
However, on terrain with sparse footholds, successful placements can be difficult to discover through random exploration alone~\cite{wang2025beamdojo,sood2025apex}.
This also makes credit assignment hard: a foot placed on the rim of a stepping stone tips the robot over only several actions later, and RL has to work out which action caused the fall~\cite{jenelten2024dtc,wang2025beamdojo}.
Systems for such terrain therefore add curricula, foothold rewards, planned footholds or a first stage on easier terrain~\cite{xie2020allsteps,zhuang2023robot,jenelten2024dtc,wang2025beamdojo}.
A privileged teacher still has to discover these footholds by exploration, and its student, conditioned on less and noisier information, cannot always reproduce its actions, leaving an imitation gap~\cite{weihs2021bridging,messikommer2025student}.
The resulting perception is also policy-specific and has to be re-learned for each new skill.
Modular pipelines avoid this by reconstructing terrain geometry separately from the policy~\cite{hoeller2024anymal}, but geometry alone does not tell the policy which footholds will hold.

\textit{How likely a foot is to hold where it lands}, however, can be estimated in simulation without a policy or geometric rules.  We present SOLE (Simulated Outcomes for Legged Exteroception), where we simulate the robot's foot together with its ankle joints and place it at random positions and orientations across a terrain.
Since whether a foot holds depends on more than just its position, we load it with 0.5 to 1.5 times the weight of the full robot, push the load sideways and vary the friction, and record whether the foot holds (\cref{fig:system}).
A single GPU can run half a million such drops per minute.
We then fit a small network to the outcomes, giving us for any terrain the estimated probability that the foot holds at each position and orientation, which we call the \emph{foothold affordance}. Because we run the drops outside policy training, we can sample and label the footholds a policy will never try as densely as the ones it would, mitigating some of the limitations of on-policy RL.

We use these foothold affordance labels in two places. First, we train a recurrent encoder of 0.7\,M parameters, a small model that runs onboard alongside the control policy, to predict the foothold affordance and the terrain height from raw LiDAR scans and depth images.
This encoder keeps a memory of the ground it has seen, because a legged robot's sensors often cannot see the ground under its next steps~\cite{yang2023neural}, as on the Unitree G1, whose head-mounted LiDAR never sees the ground within a meter of its feet.
Second, we train a downstream locomotion policy on top of this frozen encoder in a single RL training pass with noisy sensor data, where the affordance labels guide this training in two ways.
An episode ends as soon as a foot lands where the affordance is low, so the policy is penalized for the step itself rather than for the fall that follows, simplifying credit assignment.
The labels also act as a potential field over the terrain: a penalty on low affordance under each standing foot, backpropagated through our learner's differentiable model of the robot, pushes the feet from edges toward ground with a higher affordance.
However, since these labels are only an estimate, we still let the policy freely choose its own footholds.
The termination applies only where the affordance is low, and the penalty applies below a threshold.
Among the remaining footholds, the policy learns which ones to use from its own outcomes.
Our contributions are the following:
\begin{itemize}
    \item We generate policy-independent foothold affordance labels through simulated foot drops. These labels supervise a lightweight, reusable recurrent encoder that predicts terrain heights and foothold affordances from raw LiDAR and depth (\cref{sec:drops,sec:encoder,sec:exp_perception}).
    \item We train a locomotion policy using the frozen encoder in a single RL stage, guided by the affordance labels through early terminations and a potential field. Training with domain randomization and noisy sensor data allows zero-shot deployment on-robot (\cref{sec:policy,sec:exp_loco}).
    \item In simulation, \sole achieves a 95\% success rate across 34 terrain kinds, compared to 84\% for the state-of-the-art baseline, and 75\% vs.\ 51\% on the most challenging terrains, even outperforming the baseline's privileged teacher. On a real Unitree G1, it traverses stairs and stepping stones and generalizes to out-of-distribution scenarios such as running escalators, using only onboard sensing (\cref{sec:exp_compare,sec:exp_hw}).
\end{itemize}

\section{Related work}
\label{sec:related}

\textbf{Perception for legged locomotion.}
Most often, the perception of a legged robot provides geometry, either as an elevation map fused from scans and a state estimate~\cite{fankhauser2018probabilistic,miki2022elevation,miki2022learning} or as heights reconstructed by a network from depth and LiDAR~\cite{hoeller2022neural,hoeller2024anymal,zhang2026agile}, and the policy then learns which shapes hold a foot.
Other methods learn the perception features together with the policy, either by distilling a teacher with privileged terrain information into a student~\cite{agarwal2022legged,zhuang2023robot,cheng2024extreme,zhuang2024humanoid,zhang2026rpl}, or through the task reward alone, from raw depth~\cite{zhu2026hiking}, point tokens~\cite{li2026unipoint}, voxelized LiDAR~\cite{ben2026gallant} or a world model of depth~\cite{liu2026wmloco}.
Further work adds a volumetric memory of past depth~\cite{yang2023neural}, a learned gaze~\cite{li2026taga}, queries at predicted touchdowns~\cite{dong2026footquery,heyrman2026watch} or general-purpose image, depth and point features~\cite{oquab2024dinov2,simeoni2025dinov3,yang2024depthv2,wu2025sonata,patel2026defm}.
In all of these, the policy has to find out from its own trials which footholds hold, guided at most by hand-designed foothold terms (see below), which is slow where good footholds are rare~\cite{jenelten2024dtc,wang2025beamdojo,zhang2024risky}.
We instead label footholds with simulated foot drops before any policy is trained.
Our encoder learns to predict these labels and the terrain heights from raw sensors, so its perception depends on neither a teacher nor a policy's experience.

\noindent \textbf{Learning on sparse footholds.}
Systems for sparse footholds ease exploration by adding a curriculum of stepping targets~\cite{xie2020allsteps}, softening the terrain in a first stage~\cite{zhuang2023robot,wang2025beamdojo}, tracking footholds from a planner~\cite{jenelten2024dtc} or adding a model-based plan in the loop~\cite{crismariu2026march}.
Early termination focuses RL on useful states~\cite{peng2018deepmimic,chanesane2024cat}, but ending an episode after a misstep can also hinder exploration, since the reward for a placement arrives only after the step~\cite{wang2025beamdojo}.
We instead end the episode at the failing touchdown itself, before the fall, and train in a single stage without softened terrain or a planner.
Like SuperMimic~\cite{liao2026supermimic} and other first-order model-based RL methods~\cite{hafner2020dream,xu2022accelerated}, our trainer backpropagates returns through a learned dynamics model, so the labels' penalty also acts as a potential field on the feet.

\noindent \textbf{Foothold quality without a policy.}
Footholds are usually judged by geometric rules. Footstep planners score them by slope, roughness, supported sole area and distance to edges~\cite{jenelten2022tamols,grandia2023perceptive,griffin2019footstep}, and RL systems turn such terms into rewards, edge penalties, masks of unsafe footsteps or a terrain affordance, with weights set by hand~\cite{cheng2024extreme,wang2025beamdojo,omar2023safesteps,ly2026tactful}.
Other work labels terrain by interaction, from the robot's real steps~\cite{wellhausen2019should} or from simulated trials of the whole robot~\cite{chavez2018learning,frey2022locomotion,muhamad2024robust}, so the labels depend on the controller that collected them.
Closest to our work, foothold costs for planners have been learned from real or simulated slips~\cite{hoepflinger2013unsupervised,belter2011rough} and from simulated data across foot designs~\cite{tolomei2025learning}.
Like them, we judge a foothold by whether the foot holds there.
Our drops, however, simulate the robot's own foot on its compliant ankle under random loads, pushes and friction, so they capture tipping and falling as well as slipping.
They need neither hand-set weights nor a walking controller, and we use the labels differently: to train perception from raw sensors and to guide RL, rather than to score a planner's footholds.

\noindent \textbf{Simulated outcomes as labels.}
Simulation can be used to supervise perception at scale, with rendered ground truth such as depth, optical flow and segmentation~\cite{greff2022kubric,raistrick2023infinigen}.
Beyond rendered labels, it can also provide the outcomes of physical interaction.
This relates to the notion of affordances, i.e., what an environment offers an agent given its body~\cite{gibson1979ecological,warren1984perceiving}, which robots have learned from real-world trials of grasping and poking~\cite{pinto2016supersizing,agrawal2016learning}, from simulated interaction with objects~\cite{mo2021where2act} and from exploration~\cite{nagarajan2020learning}.
Most related to us, Dex-Net~\cite{mahler2017dexnet} learns from a large synthetic dataset of grasps to predict, from depth, the probability that a grasp succeeds under perturbations.
\sole brings this idea to locomotion: simulated foot drops provide labels to supervise perception from raw sensors and guide policy training.

\section{Method}
\label{sec:method}

\begin{figure*}[t]
  \centering
  \includegraphics[width=\textwidth]{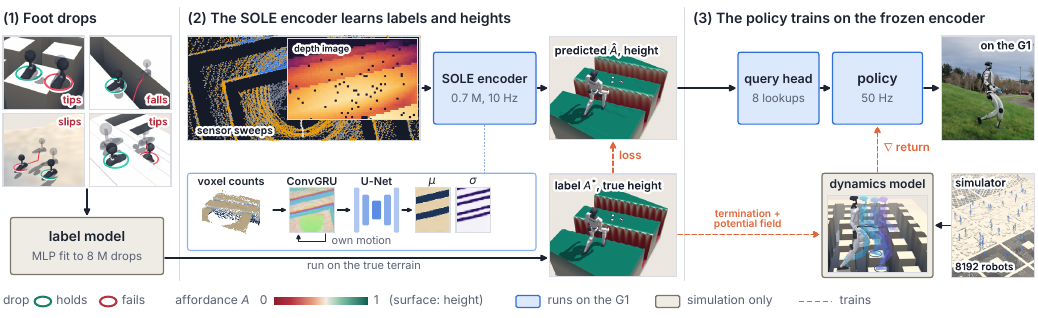}
    \caption{\textbf{Simulated foot drops supervise perception and policy training.}
    (1)~Before training, we drop the G1's foot onto simulated terrain and record whether it holds (teal) or fails (red) by tipping, falling, or slipping. A label model fitted to 8\,M drops gives the affordance label $\Af^\star$ on any terrain.
    (2)~The \sole encoder learns to predict $\Af^\star$ and the terrain height from LiDAR (orange) and depth (blue) scans, over the previous 2\,s of returns (grey), which cover ground the newest sweep misses.
    (3)~The policy reads the frozen encoder's map at eight lookups and trains through a learned dynamics model (ghosts: its predicted poses over 0.64\,s), with the labels as terminations and a potential field.
    Only the blue modules run on the robot, using data from onboard sensors only.}
  \label{fig:system}
\end{figure*}

We use \sole to train a velocity-conditioned policy that walks over terrain such as stairs, gaps and stepping stones from onboard LiDAR, depth and proprioception.
The pipeline (\cref{fig:system}) consists of three stages: labeling footholds with foot drops (\cref{sec:drops}), training the encoder (\cref{sec:encoder}) and training the policy on the frozen encoder (\cref{sec:policy}).

\subsection{Foothold affordance from foot drops}
\label{sec:drops}

A step can cause locomotion failure in two different ways.
First, \textit{foothold failure}, where the foot tips off an edge, slips, or falls into a gap.
Second, \textit{balance failure}, where the foot holds but the robot loses balance later.
Foothold failure mainly depends on the foot and ankle placement and the ground under them, while balance failure also depends on the robot's momentum and the actions that follow, which the policy must learn to control.
We therefore evaluate only whether a foot landing at a given spot supports the robot's weight, leaving balance control to the policy.
Consider a foot that touches down at position $\mathbf{x}$ with sole yaw $\psi$, while the robot's other foot, the stance foot, stands on ground at height $z_\text{ref}$.
We define its foothold affordance as
\begin{equation}
  \Af(\mathbf{x}, \psi \mid \mathbf{u}) = \Pr\left[\, \text{the foot holds} \mid \mathbf{x}, \psi, \mathbf{u} \,\right],
  \label{eq:hold}
\end{equation}
where $\mathbf{u}$ is the touchdown state (foot velocity, sole roll and pitch).
The load on the foot, the friction and how the body sways over the new foothold change from step to step, so we draw them at random, and $\Af$ is the probability that the foot holds over these draws.
A foot fails to hold if it falls (it never touches down or comes to rest far below $z_\text{ref}$), tips (the sole or the load tilts too far, an ankle joint reaches its limit, or the sole rests on a line instead of an area) or slips (it slides after first contact), with thresholds and an example of each in the supplement.
On the robot, we use $\Af(\mathbf{x}, \psi) = \Af(\mathbf{x}, \psi \mid \mathbf{u}_0)$ at a nominal touchdown $\mathbf{u}_0$ with a level sole.

\noindent \textbf{Foot drops.}
\Cref{eq:hold} has no closed form, since it depends on how the sole settles under the ankle and the load, but we can estimate it by simulating many touchdowns.
In each drop, we simulate the G1's foot, with a flat sole model, on its two ankle joints (pitch and roll), which are actuated with their PD gains, torque limits, and joint ranges, so the sole can settle onto uneven ground under the load.
In place of the rest of the robot, a rigid load of 17.5 to 52.5\,kg (0.5 to 1.5 times the G1's 35\,kg, from sharing its weight in double support to the impact of a landing) sits on the ankle, and a torque keeps it upright as the body would.
After touchdown, a horizontal force of up to 0.3 times the load's weight pushes the load.
At each drop we sample a foot position and yaw, a stance point behind it that sets $z_\text{ref}$, a touchdown velocity and sole tilt, the friction and the push (ranges in the supplement), and we record the outcome after 0.6\,s.

This is the main difference from learning footholds during RL, where a policy only learns about the footholds its own steps reach, and these change as it improves.
We instead sample drop sites over the whole terrain, so the footholds that a policy would avoid are labelled as densely as those it would choose, and no policy's behavior shapes the labels or the perception we train on them.
We find that the ankle matters in this stage: on a stair edge, a bare foot tips over the edge where the same foot on the G1's PD-controlled ankle settles on the tread and holds (supplement). Therefore, if we only label bare-foot drops, the model would wrongly reject 25 to 40\% of the stair footholds a good policy can actually use.

\noindent \textbf{From drops to dense labels.}
Each drop gives one outcome at one foothold, but the encoder and the policy need a label at every point of the terrain.
We therefore fit a small MLP (29\,k parameters) with a binary cross-entropy loss to 8\,M drops over our 21 training terrain kinds, of which 77\% hold and the rest tip (11\%), fall (9\%) or slip (3\%).
The MLP reads the touchdown state $\mathbf{u}$ and a $7{\times}4$ grid of terrain heights under the sole ($24{\times}12$\,cm at 4\,cm spacing), aligned with the sole's yaw and measured from $z_\text{ref}$.
Since it does not see the load, the push, or the friction, it learns the average outcome over them, which is the probability in \cref{eq:hold}.
Applied to the true terrain, this label model gives the \emph{affordance label} $\Af^\star$ at any point, sole yaw, and touchdown, and we use the drops only to fit and evaluate it.
Simulating all 8\,M drops takes under 20 minutes on one GPU, less than 5\% of the time it takes to train one policy.

\subsection{Heights and affordance from raw sensors}
\label{sec:encoder}

While affordance labels are defined on the true terrain, the real robot can only use its onboard sensors.
So, we train the SOLE-encoder that predicts terrain height and the affordance directly from raw onboard sensors, without external odometry and entirely in simulation.
Its output is a map of heights and affordance around the robot, which the policy reads (\cref{sec:policy}).

\noindent \textbf{Inputs and memory.}
The Unitree G1 has a Livox MID-360 LiDAR and an Intel RealSense D435 depth camera on its head.
The placement of these sensors makes memory necessary for locomotion since none of them see close to the feet.
Hence, every 0.1\,s, we count the returns of one LiDAR sweep and a $64{\times}40$ grid of depth rays in a voxel grid around the robot ($3.2{\times}3.2$\,m at 4\,cm), leveled using the IMU's roll and pitch.
Using a convolutional GRU, we integrate these grids over time.
As the robot moves between scans, the SOLE-encoder estimates its own motion, a planar translation and yaw, and the change in stance height, starting from the gyroscope's yaw, and shifts the memory by it.

\noindent \textbf{Outputs.}
A convolutional decoder with skip connections (a U-Net~\cite{ronneberger2015unet}) maps the memory to three outputs on a 4\,cm grid: the terrain height relative to the robot's stance level $z_\text{ref}$ (approximately its pelvis height minus the nominal pelvis height), the height's uncertainty, and the predicted affordance $\hat\Af$ for a given sole yaw and touchdown.
On the robot, we read $\hat\Af$ at the nominal touchdown $\mathbf{u}_0$.
The encoder has 0.7\,M parameters and runs at 10\,Hz (\cref{fig:system}, step 2).

\noindent \textbf{Training in simulation.}
We train the encoder on sensor scans that we render from a sensor rig moving along random paths over the simulated terrains.
Hence, like the labels, its training data does not depend on any policy.
The sensor model includes range noise, dropouts, occlusion by the robot, mount and IMU errors, and the artifacts of stereo depth.
The encoder regresses heights to the true terrain at the time of each sweep, the affordance to the label model on that terrain (at random sole yaws and touchdowns), and its motion estimate to the true motion.

\noindent \subsection{Training a policy with affordance labels}
\label{sec:policy}

\begin{figure}[t]
  \centering
  \includegraphics[width=\linewidth]{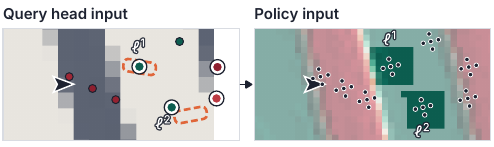}
  \caption{\textbf{Where the policy reads the map.}
  Left: the query head selects eight lookup points from the 10\,cm height map: four supervised by touchdown locations (rings) and four learned through policy training (dots). Dashed outlines mark actual touchdowns; colors indicate predicted foothold affordance $\hat\Af$ (teal: safe; red: unsafe).
  Right: the policy reads the 4\,cm map only at these lookup points, a glimpse of five heights at each (dots), and the heights and $\hat\Af$ in a $5{\times}5$ touchdown patch at $\boldsymbol\ell^1$ and $\boldsymbol\ell^2$.
  }
  \label{fig:lookups}
\end{figure}

We train the policy in a single stage on the frozen encoder, so it experiences the same noisy, delayed and partial maps it will see on the robot.

\noindent \textbf{Affordance labels in training.}
The labels give the policy two signals before a fall.
First, a training episode ends as soon as a foot touches down where $\Af^\star < 0.5$ (the threshold rises from 0.2 early in training), so the policy is penalized for the step itself rather than for the fall that follows.
Second, every foot standing on ground with a low $\Af^\star$ is penalized at each control step (supplement).
Since our trainer backpropagates returns, the discounted sums of future rewards, through a differentiable model of the robot (below), this penalty acts as a potential field over the terrain: its gradient pushes a standing foot from an edge toward ground with a higher $\Af^\star$, remaining flat where $\Af^\star$ is high.
However, since the labels are only an estimate, we still let the policy choose its own footholds.
A touchdown where $\Af^\star$ exceeds 0.5 never ends an episode, and standing where $\Af^\star$ exceeds about 0.88 costs nothing, so among these footholds the policy learns from its own outcomes which ones to use.
The policy never reads $\Af^\star$, only the encoder's $\hat\Af$.

\noindent \textbf{Reading the map where the feet land.}
Whether a step succeeds depends mostly on the terrain where the foot lands.
People walking over rough terrain accordingly keep their gaze on their upcoming footholds~\cite{matthis2018gaze}, and we let the policy do the same.
The whole map at 4\,cm has thousands of cells per channel, most of them far from the next footholds, while a coarse map loses the edges that decide whether a foot holds.
We therefore let the policy decide where to look.
A query head $g$ places eight lookup points $\boldsymbol\ell_t$ on the map, and a policy network $\pi$ reads the map at full resolution only there (\cref{fig:lookups}).
The query head reads the proprioceptive history $\mathbf{o}_t$, the velocity command $\mathbf{c}_t$ and a coarse $17{\times}11$ view $\mathbf{h}_t$ of the predicted heights, and places the lookup points in a box from 0.4\,m behind to 1.2\,m ahead of the pelvis.
We train four of them with a regression loss to land on each foot's next two touchdowns, which we take in hindsight from where the feet landed in the rollout.
To avoid handcrafting everything else the policy needs to see, such as the ground beside the stance foot or an obstacle under the swinging leg, the other four lookup points have no target, and the query head $g$ learns from the return alone to place them wherever they help.
At every lookup, the policy takes a local sample of the map, which we call a glimpse $M_t$: the heights on a five-point stencil, at the lookup and 5\,cm from it along each axis, interpolated bilinearly, one height from the map blurred by 5\,cm, the uncertainty $\sigma$ there and whether the map covers the point.
At the next touchdown of each foot, $\boldsymbol\ell^{1,2}_t$, a touchdown patch $P_t$ adds, interpolated the same way, a $5{\times}5$ grid (at 5\,cm resolution) of heights, their uncertainty and $\hat\Af$ for a sole along the heading, and the three spots within 15\,cm with the highest $\hat\Af$, with their offsets.
The policy network maps these readings, the command, the map's age $\tau_t$ and 0.2\,s of proprioception (joint positions and velocities, angular velocity, gravity direction and previous action) to a target for each of the G1's 29 joints:
\begin{equation}
  \begin{aligned}
  \boldsymbol\ell_t &= g(\mathbf{o}_t, \mathbf{c}_t, \mathbf{h}_t),\\
  \mathbf{q}^\ast_t &= \mathbf{q}_0 + \boldsymbol\alpha \odot \pi\big(\mathbf{o}_t, \mathbf{c}_t, \tau_t, M_t(\boldsymbol\ell_t), P_t(\boldsymbol\ell^{1,2}_t)\big),
  \end{aligned}
  \label{eq:policy}
\end{equation}
with $\mathbf{q}_0$ the default pose and $\boldsymbol\alpha$ a per-joint action scale, and the joints' PD controllers track $\mathbf{q}^\ast_t$ at 50\,Hz.
Both networks train from long-term returns, and since glimpses are differentiable in the lookup positions, the return's gradient also adjusts these lookups.
No odometry moves the map, so it stays at the pose at which it was scanned.
Its age $\tau_t$, the time since that scan, combines the sensing and computing latency with the wait for the next 10\,Hz update, and we draw it between 20 and 160\,ms in training.

\noindent \textbf{RL training.}
Following SuperMimic~\cite{liao2026supermimic}, we train with first-order model-based RL, which takes the analytic gradient of the return through a learned model instead of estimating it from sampled returns.
Each iteration collects transitions in Newton~\cite{newton2025}, fits a dynamics model that predicts the robot's next state (SuperMimic's world model), and backpropagates returns through 0.64\,s imagined rollouts of this model, not of the simulator, bootstrapped by a critic~\cite{hafner2020dream,xu2022accelerated}.
SuperMimic trains only on flat ground, so we change it in three ways for terrain and perception.
First, the dynamics model reads the terrain instead of learning it, and we evaluate contacts, rewards, terminations and the label model on the true terrain at each imagined pose.
Second, imagined rollouts render no sensors, so the policy reads the encoder's map from before the rollout, moved to the robot's pose at each imagined scan.
Third, a sharp map's slope is zero on flat cells and huge at a wall, so the lookups take a surrogate gradient from the map blurred at 5, 15 and 40\,cm, while the glimpses keep their heights.
The policy is rewarded to track the commanded velocity and heading, with standard regularization and a gait-symmetry term. Further details are in the supplement.
We train on 21 terrains at 10 difficulty levels, using a success-guided curriculum~\cite{zhang2026balanced}.

\section{Experiments}
\label{sec:experiments}

We evaluate \sole based on four key questions.
\emph{Q1:} How good is the encoder as a perception module? (\cref{sec:exp_perception})
\emph{Q2:} Do the labels make policy training faster and the final policy better? (\cref{sec:exp_loco})
\emph{Q3:} How does \sole compare with existing perceptive locomotion systems? (\cref{sec:exp_compare})
\emph{Q4:} Does \sole transfer to a real robot? (\cref{sec:exp_hw})

\noindent \textbf{Benchmark.}
We train our SOLE-encoder and policy on 21 different terrains.
The test set contains 34 terrains, which adds 13 held-out ones from AME-2~\cite{zhang2026agile} and Watch Your Step (WYS)~\cite{heyrman2026watch}.
Each kind has 10 difficulty levels, scaling parameters such as step height, gap width, or stone spacing. We test levels 1, 3, 5, 7, 9, and 10 with 8 robots on each of 2 terrain seeds.
We consider an episode successful if the robot walks 3.5\,m along the commanded heading without falling.
Of these, 12 kinds are \emph{foothold-critical}: stones, rocks, pallets, beams, slats, climbs and hurdles.
We report the success rate on three sets: \setAll (all 34 kinds), \setHeld (the 13 held-out kinds) and \setHard (levels 9 and 10 of the 12 foothold-critical kinds).
We test with nominal dynamics and, to compare with other methods, also under \emph{matched} dynamics randomization (DR), which follows AME-2's training ranges.

\subsection{Q1: How good is the SOLE-encoder?}
\label{sec:exp_perception}

\begin{table}[t]
  \centering\footnotesize
  \setlength{\tabcolsep}{2pt}
  \begin{tabular}{@{}lccccccccc@{}}
  \toprule
   & \multicolumn{3}{c}{AUROC $\uparrow$} & \multicolumn{3}{c}{Height err.\ [cm] $\downarrow$} & \multicolumn{3}{c}{Success [\%] $\uparrow$} \\
  \cmidrule(lr){2-4}\cmidrule(lr){5-7}\cmidrule(l){8-10}
  Method & L+D & D & L & L+D & D & L & L+D & D & L \\
  \midrule
  Mapper$^\dagger$ & .889 & .893 & .777 & 8.8 & 10.8 & 10.7 & -- & -- & -- \\
  \midrule
  \sole (no mem) & .945 & .940 & .883 & 8.1 & 10.8 & 9.6 & 84.9 & 84.2 & 75.0 \\
  \rowcolor{oursrow} \sole (2\,s mem) & \textbf{.964} & \textbf{.961} & \textbf{.942} & \textbf{5.7} & \textbf{7.6} & \textbf{7.0} & \textbf{90.3} & \textbf{88.9} & \textbf{88.7} \\
  \bottomrule
  \end{tabular}
    \caption{\textbf{Encoder accuracy with and without memory} on \setHeld, with LiDAR and depth (L+D), depth alone (D) and LiDAR alone (L).
    Success is that of one fixed policy reading each encoder.
    $^\dagger$GPU elevation mapper~\cite{miki2022elevation} with perfect odometry; its AUROC is the label model applied to its heights.}
  \label{tab:memory}
\end{table}

\textbf{Height accuracy and memory.}
Without any external odometry, our SOLE-encoder maps the terrain more accurately than a GPU elevation mapper~\cite{miki2022elevation} which fuses the scans given perfect odometry (\cref{tab:memory}).
Within 1\,m of the robot, our height error on \setHeld is 5.7\,cm against 8.8\,cm, and affordance AUROC is 0.964 against 0.889 for the label model on the mapper's heights, with both sensors.
The head sensors see little of this meter, and the mapper leaves 13 to 26\% of its cells unobserved.
Our SOLE-encoder fills them from memory, and without memory its error rises to 8.1\,cm.
The affordance of the encoder without memory stays almost as accurate (0.945), but a policy reading it succeeds 5 points less often, and 13 to 27 points less on narrow footholds, pallets, and wide gaps, where the next footholds lie outside the current sweep.

\noindent \textbf{Training terrain.}
We find that most of the accuracy comes from the first few training kinds, as long as they cover different ways a foothold can fail.
We train encoders on 1 to 18 kinds, added in three random orders, and their AUROC on \setHeld rises from 0.901 with one kind to 0.953 with four and 0.964 with 18.
Encoders that saw no kind with missing support, such as gaps, stones, beams, slats, or rocks, score 0.76 to 0.79 on the six held-out kinds with missing supports, and a single such kind in training increases the accuracy from 0.89 to 0.94.
Since the drops can label a new kind in minutes, adding a terrain kind with a new way of foothold failure, for example moving terrain, is cheap.

\noindent \textbf{Comparison with a depth foundation model.}
We train two policies without our labels on the frozen features of DeFM~\cite{patel2026defm}, a depth foundation model for robotics.
Both policies use only depth cameras for a fair comparison (AUROC 0.961 vs.\ 0.964, \cref{tab:memory}).
The first policy reads the last 2\,s of depth image features and reaches 65.4\% on \setAll, failing on gaps, sparse footholds and pallets (\cref{tab:bench}).
The second uses our encoder's memory architecture, trained to predict heights but not the affordance, and reaches 89.6\% on \setAll and 49.5\% on \setHard, close to our heights-only policy (88.8\% and 47.2\%), while \sole reaches 95.0\% and 74.7\%.

\noindent \textbf{SOLE-encoder with other policies.}
Since the encoder also predicts heights and is not conditioned on any policy, it is usable by other policies.
On \setAll, the released AME-2 teacher reaches 89.6\% with the true terrain and 88.0\% with our encoder's map, while its student, which we distill with AME-2's code and recipe, reaches 84.1\% (\cref{tab:bench}).

\subsection{Q2: Do the labels help policy training?}
\label{sec:exp_loco}

\begin{table*}[t]
  \centering
  \resizebox{\textwidth}{!}{\begin{tabular}{lccccccc@{\hspace{8pt}}c@{\hspace{6pt}}c}
\toprule
& \multicolumn{7}{c}{Terrain family} & & \\
\cmidrule(lr){2-8}
Method & rough & stairs & climbs, drops & gaps & obstacles & sparse footholds & pallets, mixed & \setHard & \setAll \\
\midrule
\multicolumn{10}{l}{\textit{Complete systems on onboard sensors}} \\
\quad AME-2+TAGA student (its LiDAR mapping) & 97.8 & 82.6 & 91.7 & 87.5 & 85.4 & 68.5 & 77.1 & 51.0 & 84.1 \\
\quad WYS (elevation map) & 96.1 & 83.6 & 83.3 & 80.5 & 81.8 & 51.5 & 76.6 & 34.4 & 78.1 \\
\quad RPL (two depth cameras) & 97.2 & 80.2 & 64.1 & 51.8 & 70.1 & 22.0 & 38.0 & 5.7 & 60.3 \\
\quad Hiking in the Wild (raw depth, RL only) & 99.9 & 90.1 & 64.6 & 35.2 & 95.6 & 24.6 & 37.5 & 10.4 & 63.6 \\
\quad Gallant (raw LiDAR voxels, RL only) & 81.1 & 73.7 & 69.8 & 24.2 & 71.4 & 16.1 & 31.0 & 10.9 & 51.8 \\
\quad Heights only, same trainer (LiDAR + depth) & 99.9 & 96.3 & 87.2 & 97.7 & 94.7 & 67.9 & 85.1 & 47.2 & 88.8 \\
\rowcolor{oursrow}
\quad \sole (ours; LiDAR + depth) & \textbf{100.0} & \textbf{97.6} & 89.3 & \textbf{99.7} & \textbf{97.8} & \textbf{85.7} & \textbf{97.9} & \textbf{74.7} & \textbf{95.0} \\
\midrule
\multicolumn{10}{l}{\textit{Our trainer, frozen DeFM depth features, no labels}} \\
\quad frame stack (last 2\,s) & \textbf{100.0} & 93.0 & 84.0 & 25.3 & 93.0 & 23.7 & 44.0 & 24.3 & 65.4 \\
\quad through our memory & \textbf{100.0} & 96.9 & 86.7 & 98.2 & 94.5 & 69.8 & 88.5 & 49.5 & 89.6 \\
\midrule
\multicolumn{10}{l}{\textit{AME-2 teachers on our onboard map, and on the true terrain (grey)}} \\
\quad AME-2+TAGA teacher, our map & 97.6 & 88.8 & \textbf{95.3} & 99.2 & 83.1 & 73.1 & 83.1 & 56.2 & 88.0 \\
\qquad \textcolor{gray}{true terrain} & \textcolor{gray}{97.9} & \textcolor{gray}{90.9} & \textcolor{gray}{96.4} & \textcolor{gray}{98.4} & \textcolor{gray}{85.7} & \textcolor{gray}{74.0} & \textcolor{gray}{89.8} & \textcolor{gray}{58.6} & \textcolor{gray}{89.6} \\
\quad AME-2+TAGA teacher (our terrain), our map & 99.7 & 96.4 & 84.4 & 98.7 & 91.7 & 70.1 & 84.6 & 53.1 & 88.6 \\
\qquad \textcolor{gray}{true terrain} & \textcolor{gray}{99.6} & \textcolor{gray}{94.0} & \textcolor{gray}{81.0} & \textcolor{gray}{99.2} & \textcolor{gray}{89.8} & \textcolor{gray}{77.1} & \textcolor{gray}{86.2} & \textcolor{gray}{54.4} & \textcolor{gray}{89.3} \\
\bottomrule
\end{tabular}
}
  \caption{\textbf{Benchmark results.}
  Success rate (\%) under nominal dynamics by terrain family, on \setHard (levels 9 and 10 of the 12 foothold-critical terrain kinds) and on \setAll (all 34 kinds).
  \sole (ours, highlighted) and the heights-only policy are averaged over four training seeds; DeFM over three seeds for the frame stack and one seed through our memory.
  Bold marks the best deployable result per column. Grey rows show the same policy reading the true terrain, which cannot be deployed.}
  \label{tab:bench}
\end{table*}

\begin{table}[t]
  \centering\footnotesize\setlength{\tabcolsep}{3.5pt}
  \newcommand{\msd}[2]{$#1{\scriptstyle\,\pm#2}$}
  \begin{tabular}{lccc}\toprule
  & \multicolumn{2}{c}{\setAll} & \setHard \\ \cmidrule(lr){2-3}\cmidrule(l){4-4}
  Policy & 10\,k it. & 26\,k it. & 26\,k it. \\ \midrule
  \sole w/ a geometric rule & \msd{85.0}{0.6} & \msd{91.3}{0.6} & \msd{51.7}{2.8} \\ \midrule
  heights only, no labels & \msd{76.4}{5.6} & \msd{88.8}{1.1} & \msd{47.2}{6.3} \\
  + labels in training & \msd{84.5}{1.3} & \msd{92.2}{0.8} & \msd{61.3}{4.7} \\
  + touchdown patch & \msd{87.2}{0.8} & \msd{94.3}{0.4} & \msd{70.1}{0.8} \\
  + affordance-sup.\ encoder & \msd{87.5}{1.2} & \msd{94.3}{0.4} & \msd{71.7}{1.6} \\
  \rowcolor{oursrow} + reading $\hat\Af$ (\sole, ours) & \msd{87.3}{0.4} & \msd{95.0}{0.2} & \msd{74.7}{1.1} \\
  \bottomrule\end{tabular}
    \caption{\textbf{What each part of \sole adds.}
    Success rate (\%) under nominal dynamics, mean\,$\pm$\,s.d.\ over four training seeds.
    Top: \sole with a geometric rule based encoder.
    Below: each row adds one part to the row above, ending in the full \sole.}
  \label{tab:hold_ablation}
\end{table}

To see what the labels do for training, we start from a policy that reads only heights and uses no labels, and add the parts of \sole one at a time (\cref{tab:hold_ablation}).

\noindent \textbf{Learning speed.}
\sole reaches the final success of the heights-only policy in less than half the iterations.
The labels help from the first checkpoint we evaluate: after 10\,k of the 26\,k iterations, adding only the labels raises the success on \setAll from 76.4\% to 84.5\%.
The heights-only policy ends at 88.8\%, which the policy with the labels alone reaches by 20\,k iterations and \sole by 12\,k (\soleTwelveK\%).
On one NVIDIA RTX PRO 6000 GPU, it takes 3.6 hours of training instead of 7.5, and the drops take under 20 minutes.

\noindent \textbf{Final success.}
The labels also raise the final success, especially where exploration is hardest.
After 26\,k iterations, \sole reaches 95.0\% on \setAll and 74.7\% on \setHard, against 88.8\% and 47.2\% for the heights-only policy.
On both sets, about half of the gain comes from the labels in training and a third from the touchdown patch.
The affordance adds the rest, an eighth on \setAll and a sixth on \setHard (the shares depend on the order in which we add the parts).

\noindent \textbf{Drop labels versus geometric rules.}
\label{sec:exp_labels}
We test twenty foothold rules from footstep planners and RL rewards~\cite{stumpf2014supervised,griffin2019footstep,wang2025beamdojo,grandia2023perceptive,cheng2024extreme,caron2015stability} on the exact terrain against 1\,M held-out drops (supplement).
The best rule reaches an AUROC of 0.964, against 0.981 for our label model, but to catch 95\% of the failures the rules reject 12 to 88\% of the footholds that hold, and our label model 9.1\%.
Replacing the drop labels everywhere, including in the encoder, with a geometric rule that follows footstep planners~\cite{jenelten2022tamols} lowers the success on \setHard from 74.7\% to 51.7\%, barely above a policy without any labels (47.2\%): a good foothold that the rule rejects ends every episode that steps there.

\subsection{Q3: How does \sole compare with baselines?}
\label{sec:exp_compare}

\begin{figure}[t]
  \centering
  \includegraphics[width=0.9\linewidth]{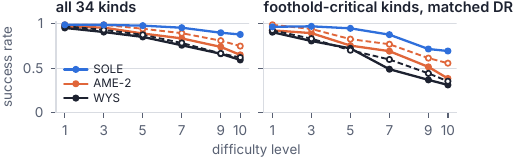}
  \caption{\textbf{Success against difficulty}, on \setAll with nominal dynamics (left) and on the 12 \setHard kinds under matched DR (right).
  Solid: onboard perception. Dashed: with privileged terrain. \sole outperforms baselines across a range of difficulty of terrain, without relying on privileged terrain.}
  \label{fig:bench}
\end{figure}

\begin{figure*}[]
  \centering
  \includegraphics[width=0.91\textwidth]{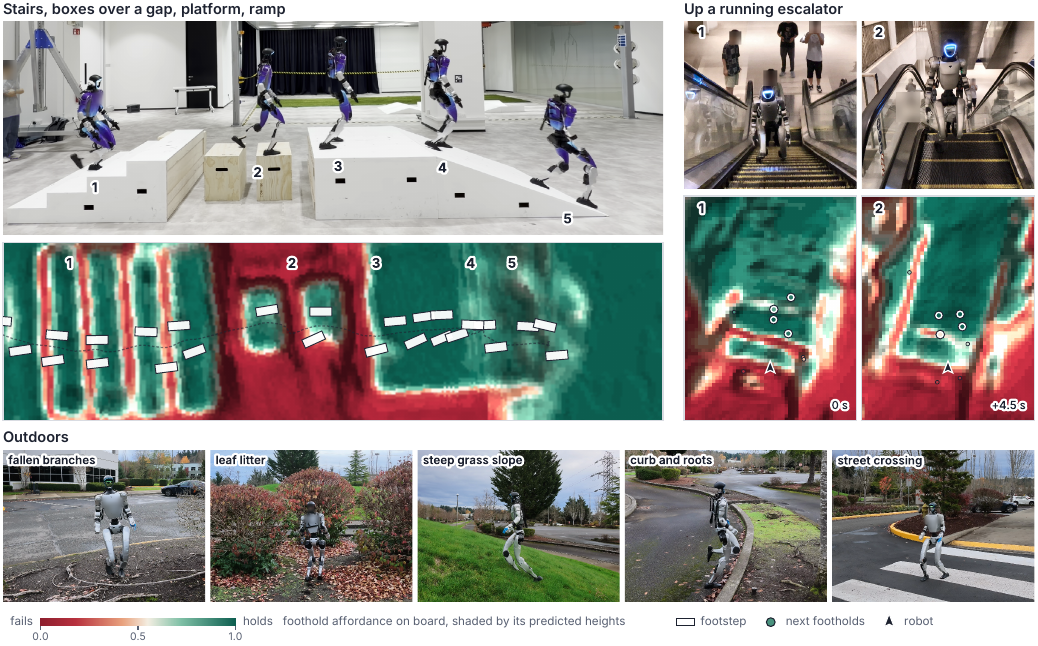}
  \caption{\textbf{On the Unitree G1.}
  Top (left): crossing stairs, stepping stones over a gap, a platform and a ramp unassisted, and (right): G1 walks up a \textit{running escalator.}
  Middle (left): the heatmap shows the course mapped by the robot along with the computed affordance, shaded by the predicted heights and placed along the encoder's motion estimate, with the footsteps it took, from its joint encoders.
  Middle (right): corresponding to each escalator snapshot, the heatmap read at that moment and the policy's next footholds.
  Bottom: outdoor runs of the SOLE policy.}
  \label{fig:real}
\end{figure*}

\textbf{Baselines.}
We compare \sole with five baselines that run from onboard sensors.
AME-2~\cite{zhang2026agile} uses teacher--student distillation that reads a learned neural map, and since no G1 student model was released, we train one with the released code.
We run the released WYS policy~\cite{heyrman2026watch} on a GPU elevation mapper~\cite{miki2022elevation} fed by the same simulated sensors and state estimate, and the released RPL depth student~\cite{zhang2026rpl}.
Gallant~\cite{ben2026gallant} and Hiking in the Wild~\cite{zhu2026hiking} learn perception from the task reward alone; we train Gallant in its own simulator and Hiking in the Wild on our terrain, with their released code.
We also test teachers that read the true terrain: the released AME-2 G1 teacher, which uses TAGA-style active gaze~\cite{li2026taga} (AME-2+TAGA), and the same teacher retrained on our training terrain.
All policies run on the same benchmark with their own sensors.

\noindent \textbf{Onboard systems.}
\sole reaches \oursNom\% on \setAll, against \studNom\% for the strongest baseline that runs from onboard sensors, the AME-2 student (\cref{tab:bench,fig:bench}).
Part of this gap comes from our trainer, since our heights-only policy already reaches 88.8\%, and the labels and the affordance add the rest.
The margin grows with difficulty: on \setHard, \sole reaches \oursFCHard\% against \studFCHard\% for the student (\oursFCHardMatched\% and \studFCHardMatched\% under matched DR).

\noindent \textbf{Privileged teacher policies.}
Interestingly, \sole outperforms even AME-2's teachers, which read the true terrain.
The released teacher reaches \teachNom\% on \setAll and \teachFCHard\% on \setHard (\teachFCHardMatched\% under matched DR).
It leads on climbs and drops (96.4\% vs.\ 89.3\%) and on \setHeld (\teachHeld\% vs.\ \oursHeld\%), but ten of the 13 held-out kinds are its own training terrain.
Retrained on our 21 training kinds, so that it never sees \setHeld either, it reaches \teachOursNom\% on \setAll, and \sole leads it on every terrain family and on \setHeld (\oursHeld\% vs.\ \teachOursHeld\%).

\subsection{Q4: Does \sole transfer to a real robot?}
\label{sec:exp_hw}
\begin{table}[t]
  \centering\footnotesize\setlength{\tabcolsep}{3.5pt}
  \begin{tabular}{@{}lc@{}}\toprule
  Terrain & Success \\ \midrule
  Stairs & 10/10 \\
  Stepping stones & 7/10 \\
  Wet grass slope, outdoors & 3/3 \\
  Stairs, boxes and ramp course (\cref{fig:real}) & 4/5 \\
  Running escalator, up & 3/3 \\
  Running escalator, down & 2/3 \\
  Outdoor walk: curbs, roots, branches, leaf litter & 7\,min, no fall \\
  \bottomrule\end{tabular}
  \caption{Zero-shot hardware runs on Unitree G1.}
  \label{tab:hw}
\end{table}

We deploy the policy zero-shot on a Unitree G1 with its onboard sensors and Jetson Orin NX (\cref{tab:hw}).
Onboard, the encoder takes 11\,ms per 10\,Hz LiDAR sweep with TensorRT, a map is ready 46\,ms after its sweep, and a 50\,Hz policy step takes 2.9\,ms (medians over 37 minutes).
On the course in \cref{fig:real}, the affordance computed onboard marks the stair edges, the gap between the boxes and the platform's edge, and 24 of the robot's 27 footsteps land where it predicted an affordance of at least 0.5 (median 0.93).
Neither the encoder nor the policy saw moving terrain in training, yet the robot walks up a running escalator in 3 of 3 trials and down in 2 of 3 (\cref{tab:hw}).

\raggedbottom
\section{Conclusion}
\label{sec:conclusion}

We presented \sole, which first trains a model to predict the quality of footholds in massively parallel simulations, before any policy is trained, and uses the outcomes as foothold affordance labels for perception and control.
A small encoder learns to predict terrain height and foothold affordance from LiDAR and depth using these labels, and can be reused by other policies without distillation.
During RL, the same labels end episodes at unsafe touchdowns and act as a potential field that guides the feet toward better support, while the policy reads the encoder's predictions at its next footholds.
With a single stage of RL, SOLE matches the final success of a heights-only policy in less than half the iterations and improves success on the hardest terrain from 47\% to 75\%.

\noindent \textbf{Limitations.}
Our foothold affordance is an approximation of how well a foot will hold, based on isolated foot drops rather than the full robot's dynamics. It could be further refined using feedback from the policy's own rollouts.
Currently, we only model foot contacts; extending the same approach to hands and arms could help the robot use additional contacts to traverse taller obstacles and more challenging terrain.

\section*{LLM Usage Statement}
We used Claude Opus 5.5 and Codex Astra to assist with code implementation and debugging. Both agents were also used to help identify relevant literature and to polish selected portions of the manuscript for clarity, phrasing, and grammar. All suggested references, code changes, and manuscript edits were reviewed and verified by the authors, who remain responsible for the scientific content and conclusions.

\section*{Acknowledgments}
This work is supported by the Home Team Science \& Technology Agency, Singapore.
We would also like to thank S K Swaminathan and Shreyansh Kansal for their help with hardware experiments.

{
    \small
    \bibliographystyle{ieeenat_fullname}
    \bibliography{main}
}

\clearpage
\maketitlesupplementary
\appendix
\providecommand{\FloatBarrier}{}
\renewcommand{\topfraction}{0.95}\renewcommand{\dbltopfraction}{0.95}\renewcommand{\bottomfraction}{0.8}
\renewcommand{\textfraction}{0.05}\renewcommand{\floatpagefraction}{0.8}\renewcommand{\dblfloatpagefraction}{0.8}
\setcounter{topnumber}{4}\setcounter{dbltopnumber}{3}\setcounter{totalnumber}{6}

\noindent The supplementary contains the following:
\begin{itemize}\setlength{\itemsep}{0pt}\setlength{\parskip}{0pt}
  \item \sole on other robots (\cref{sec:supp_robots});
  \item the foot drops (\cref{sec:supp_drops}), how their labels predict whole-body outcomes (\cref{sec:supp_wholebody}), and comparisons with twenty foothold rules from prior work (\cref{sec:supp_rules});
  \item learning speed (\cref{sec:supp_speed}), the sensors and the encoder with its ablations (\cref{sec:supp_sensors,sec:supp_ablations});
  \item details of the benchmark and baselines (\cref{sec:supp_bench}), moving terrain (\cref{sec:supp_moving}), onboard deployment (\cref{sec:supp_timing}) and implementation details (\cref{sec:supp_details}).
\end{itemize}
\section{\sole on other robots}
\label{sec:supp_robots}
We found that how much the affordance adds depends on the design of the robot's foot.
A point foot cannot tip, so a quadruped's drops only hold, slip or fall, and hence, its label is close to whether there is ground under the foot. This means that the height under the foot's center predicts a quadruped's label almost as well as the full patch does: in a small model fitted to each robot's drops, reading only this height lowers the AUROC by at most 0.05 for the quadrupeds and by 0.11 for the Unitree G1's sole.
We test what this means for the policy on a second humanoid, the EngineAI PM01, and two quadrupeds, the Unitree Go2 and the ANYbotics ANYmal C.
For each robot we drop its foot (the PM01's flat sole on its two ankle joints, the quadrupeds' spherical feet on their lower legs), fit its label model, and train its encoder on its own simulated depth cameras.
We start each robot from a heights-only policy and add the parts of \sole one at a time (\cref{tab:supp_robots}).
Unlike \cref{tab:hold_ablation}, the first step trains the encoder with the affordance while the policy still reads only its heights, which separates what the affordance does for the encoder from what it does for the policy.
The next steps add the touchdown patch, which also brings the heights' uncertainty and the learning-rate decay of \sole, then the labels in training, and finally reading $\hat\Af$.
Here we want to show that the improvement from \sole carries over to other robots, so we did not tune the training recipe for each robot as we did for the G1, and their absolute success rates are lower.
Within each robot, the rows differ only in the parts of \sole they add, and the full \sole scores above the heights-only policy in every column on all three robots.

\begin{table}[t]
  \centering\footnotesize\setlength{\tabcolsep}{3pt}
  \newcommand{\msd}[2]{$#1{\scriptstyle\,\pm#2}$}
  \resizebox{\linewidth}{!}{\begin{tabular}{@{}lcccc@{}}\toprule
  & \multicolumn{2}{c}{\setAll} & \multicolumn{2}{c}{\setHard} \\ \cmidrule(lr){2-3}\cmidrule(l){4-5}
  Policy & nominal & full DR & nominal & full DR \\
  \midrule
  \multicolumn{5}{@{}l}{\textit{EngineAI PM01 (humanoid)}} \\
  \quad heights only, no labels & \msd{68.0}{1.8} & \msd{63.2}{1.4} & \msd{11.0}{1.7} & \msd{6.9}{1.5} \\
  \quad + affordance-sup.\ encoder & \msd{67.2}{1.1} & \msd{62.5}{0.4} & \msd{11.4}{2.0} & \msd{8.9}{0.8} \\
  \quad + touchdown patch & \msd{71.6}{0.9} & \msd{67.1}{1.2} & \msd{17.0}{2.4} & \msd{14.5}{1.6} \\
  \quad + labels in training & \msd{72.0}{0.2} & \msd{67.2}{1.3} & \msd{18.6}{1.4} & \msd{13.1}{1.9} \\
  \rowcolor{oursrow} \quad + reading $\hat\Af$ (\sole, ours) & \msd{77.6}{1.9} & \msd{71.8}{1.8} & \msd{27.3}{2.3} & \msd{16.9}{1.1} \\
  \midrule
  \multicolumn{5}{@{}l}{\textit{Unitree Go2 (quadruped)$^\dagger$}} \\
  \quad heights only, no labels & \msd{75.1}{1.6} & \msd{73.2}{1.4} & \msd{10.9}{2.8} & \msd{6.6}{1.6} \\
  \quad + affordance-sup.\ encoder & \msd{74.8}{1.7} & \msd{73.0}{1.6} & \msd{11.3}{5.5} & \msd{8.0}{4.4} \\
  \quad + touchdown patch & \msd{76.1}{2.8} & \msd{74.5}{2.5} & \msd{10.6}{1.7} & \msd{8.2}{2.0} \\
  \quad + labels in training & \msd{79.7}{3.2} & \msd{78.2}{2.8} & \msd{16.8}{7.9} & \msd{13.9}{5.3} \\
  \rowcolor{oursrow} \quad + reading $\hat\Af$ (\sole, ours) & \msd{79.7}{3.2} & \msd{79.0}{2.9} & \msd{16.0}{10.5} & \msd{13.2}{4.4} \\
  \midrule
  \multicolumn{5}{@{}l}{\textit{ANYbotics ANYmal C (quadruped)$^\dagger$}} \\
  \quad heights only, no labels & \msd{75.0}{1.6} & \msd{73.9}{1.7} & \msd{25.0}{6.4} & \msd{23.8}{6.6} \\
  \quad + affordance-sup.\ encoder & \msd{74.1}{4.5} & \msd{73.2}{5.1} & \msd{25.7}{11.0} & \msd{22.9}{11.2} \\
  \quad + touchdown patch & \msd{77.1}{4.7} & \msd{75.9}{4.9} & \msd{26.4}{11.3} & \msd{26.2}{8.1} \\
  \quad + labels in training & \msd{74.1}{4.1} & \msd{73.3}{5.3} & \msd{22.6}{13.1} & \msd{21.2}{11.0} \\
  \rowcolor{oursrow} \quad + reading $\hat\Af$ (\sole, ours) & \msd{78.7}{2.7} & \msd{77.6}{2.4} & \msd{27.1}{3.6} & \msd{26.2}{4.2} \\
  \bottomrule\end{tabular}}
  \caption{\textbf{\sole on other robots.}
  Success rate (\%) after 26\,k iterations, mean\,$\pm$\,s.d.\ over three training seeds, under nominal dynamics and under the training DR (\cref{tab:supp_train}).
  Each row adds one part to the row above, ending in the full \sole.
  $^\dagger$The quadrupeds run on our 21 training kinds scaled to their size, and their \setHard is levels 9 and 10 of the six foothold-critical kinds among them.}
  \label{tab:supp_robots}
\end{table}

\textbf{Humanoid.}
The PM01 trains with the G1's recipe unchanged and runs on the full benchmark.
With \sole, the success increases by 9.6 percentage points on \setAll and more than doubles on \setHard, from 11\% to 27\% under nominal dynamics and from 7\% to 17\% under the full DR.
Over all levels, it doubles the success on stepping stones and the balance beam and adds about 25 percentage points on pallets and rocks.
The touchdown patch adds about four points and reading $\hat\Af$ another six, while the labels in training add little on top of the patch.

\textbf{Quadrupeds.}
The quadrupeds use the same training recipe with settings adapted to four legs (twelve lookups and a velocity reward that widens with the commanded speed), and they train and run on our 21 training kinds scaled to their size, by 0.6 for the Go2 and 0.75 for ANYmal.
As discussed, given their foot geometry, their overall gains using SOLE are smaller than a humanoid's.
\sole adds about five percentage points on the Go2, most of them from the labels in training, and doubles its success on rocks and stepping stones and, under the full DR, on \setHard.
On ANYmal, the gain of about four points lies within the spread of the training seeds.
So SOLE helps the most on robots where the foot geometry cannot be easily approximated as a point contact. Nevertheless, the method does show some improvement and the policies can be deployed with SOLE-encoder on board on all of these robots.

\section{Foot drops}
\label{sec:supp_drops}
We found that simulated foot drops give a better foothold proxy than geometric rules. On held-out drops, the label model separates good footholds from failures better than twenty foothold rules from prior work (\cref{sec:supp_rules}), and in whole-body rollouts of policies that never saw the labels, robots fall far more often after footholds it rates unstable than after those the contact wrench cone or the plane fit flag (\cref{sec:supp_wholebody}).
They are also simple to set up for a new robot, since their robot-specific inputs are its foot and ankle, with the gains, torque limits and joint ranges of its simulation model, and its weight, and the label models of the three robots of \cref{sec:supp_robots} reach AUROCs of 0.97 to 0.98 on held-out drops, as the G1's does (0.981).

\begin{figure*}[t]
  \centering
  \includegraphics[width=\textwidth]{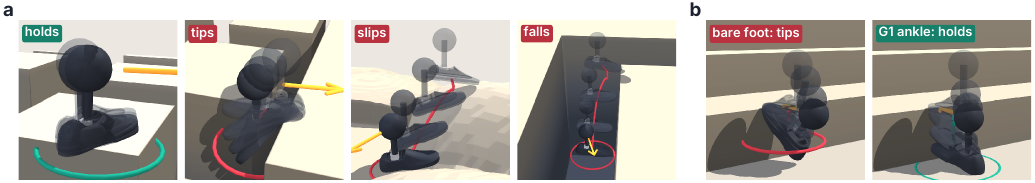}
  \caption{\textbf{Foot drops.}
  (a)~One drop for each outcome, from release to rest: the G1's foot on its two ankle joints, the load above it (sphere), the path of the foot's center (red line) and the push on the load (yellow arrow).
  The ring marks where the foot comes to rest, teal if it holds and red if it fails.
  (b)~The same touchdown on a stair edge with a bare foot, which tips over the edge, and with the foot on the G1's ankle, which settles on the tread.}
  \label{fig:supp_drops}
\end{figure*}

We drop the G1's foot on its own ankle joints, since whether a foot on an edge holds depends on how the ankle lets the sole settle after touchdown.
When the foot lands on a stair edge, only part of the sole rests on the tread.
The G1's ankle pitch and roll joints are PD-controlled with low gains (same as what the policy uses), so under the load they give way and the sole rotates onto the tread, while the rest of the body keeps the leg upright (\cref{fig:supp_drops}b, right).
For comparison, we also drop a bare foot, with the ankle locked at the touchdown tilt and no torque keeping the load upright.
The foot and the load then rotate about the edge as one rigid body and tip over once their center of mass is past the edge (\cref{fig:supp_drops}b, left).
The ankle's range limits how far the sole is able to settle: the G1's ankle rolls by at most $15^\circ$, and a sole that would need more roll to rest on the ground drives the joint to its limit, which we count as a tip.
\Cref{fig:supp_drops}a shows one drop for each outcome.

\textbf{Sampling.}
Each drop places the foot center at a random point of the terrain with a random yaw, and the stance foot 0.25--0.4\,m behind it, as after a step, so that the ground under the stance foot sets $z_\text{ref}$.
The foot is released 1.5\,cm above the terrain with a forward velocity sampled from $-0.2$ to $0.5$\,m/s, a lateral one from $\pm0.2$\,m/s, a downward one of 0.05 to 0.6\,m/s and a sole roll and pitch of $\pm0.15$\,rad.

\textbf{The rest of the robot.}
The load stands in for the rest of the robot, which acts on the foot in two ways.
First, the hips and the other leg keep the torso upright over the foot, and a PD torque on the load (400\,Nm/rad, at most 200\,Nm) plays this role by pulling the load back toward upright.
On an edge, this torque keeps the load upright while the sole turns under the ankle (\cref{fig:supp_drops}b), and a foothold that still tilts the load by more than $10^\circ$ against it counts as a tip.
Second, the body keeps moving over the foot after touchdown as it brakes, sways and pushes off, which also loads the foot horizontally, in a direction that changes from step to step.
We model this with a horizontal push on the load of up to 0.3 times its weight, in a random direction, from touchdown on.
Since this is at most the lowest friction coefficient we sample, the push alone can hardly slide a flat foot on level ground, while on a slope, where the weight already pulls the foot downhill, the same push can make it slide, and the steeper the slope, the more friction the foot needs to hold.

\textbf{Nominal touchdown.}
When the policy reads the affordance of a foothold, it does not yet know how its foot will land there.
The encoder's affordance on the robot and the labels that guide policy training are therefore evaluated at one nominal touchdown $\mathbf{u}_0$, with a foot velocity of $(0.15, 0, -0.3)$\,m/s in the sole's frame and a level sole, near the middle of the sampled ranges.

\textbf{Outcomes.}
The foot falls if it never touches down or comes to rest more than 0.25\,m below $z_\text{ref}$.
It tips if the sole rolls by more than $15^\circ$ or pitches by more than $25^\circ$, the load tilts by more than $10^\circ$, an ankle joint reaches its limit, or the sole rests on a line instead of an area.
It slips if it slides more than 4\,cm after first contact.

\textbf{Label model.}
The label model is an MLP ($33{\to}128{\to}128{\to}64{\to}1$, 29\,k parameters) that reads the 28 heights of the $7{\times}4$ grid and the touchdown state, which consists of the foot velocity in the sole's frame and the sole's roll and pitch.
It does not see the friction, so it predicts the average outcome over the sampled friction range.
We train it with binary cross-entropy for 30 epochs on 8\,M drops (8 terrain seeds, 21 kinds) and validate it on 1\,M drops on another terrain seed.
In training, we jitter $z_\text{ref}$ by $\pm5$\,cm, since on the robot it is estimated from the pelvis height, and we read the heights from the terrain blurred by 2\,cm and clamped to $\pm0.5$\,m.

\section{Drop labels in whole-body rollouts}
\label{sec:supp_wholebody}
Since a drop is a proxy for a stable foothold, we also test how well its labels predict what happens to footholds when the whole robot walks.
We record the benchmark rollouts of five policies on all 34 kinds and two terrain seeds.
To make sure that our labels do not bias the test, three of these policies never trained with the drop labels: the heights-only policy of \cref{tab:hold_ablation}, whose encoder was also trained without them, and the released AME-2 teacher and WYS.
We also record \sole and the policy trained with the plane-fit rule, whose encoder trunk keeps features learned from the labels (\cref{sec:supp_rules}).
For each foothold, we record whether the robot falls within 1\,s of the touchdown, and we count the foothold as failed if it is followed by such a fall, if the foot steps into a gap, or if, while the sole is flat on the ground, the foot slides more than 4\,cm or the sole tilts beyond the tip angles of the drops.
We compare the affordance $\Af^\star$ of each foothold at the nominal touchdown, which the encoder learns and the policy trains with, with the strongest rule of \cref{sec:supp_rules}, the contact wrench cone in its nominal and robust forms, and with the plane fit of footstep planners that replaces the labels in \cref{tab:hold_ablation}, both reading the exact terrain.

When a robot steps where the labels predict failure, it falls far more often than where the rules do.
Among the 5\% of footholds that each method rates least stable, 12\% are followed by a fall within 1\,s for the labels, against 5 to 6\% for the rules, and on \setHard 48\% against 12 to 22\% (\cref{tab:supp_wholebody}).
The labels lead in the same way on the held-out kinds and for each policy on its own, including \sole and the policy trained with the plane fit.

The label is best read as a conservative risk signal, since it gives the probability that the foot holds in a drop, where only a bounded torque keeps the load upright, while on the whole robot the other leg and the next step catch many footholds that would tip in a drop.
This is how the termination uses it: it stops fewer than half as many footholds that hold as the plane fit does, and the footholds it stops fail more than six times as often as the rest.

\textbf{Where \sole still fails.}
On \setHard, a quarter of \sole's runs in these rollouts do not cross, most of them through a fall.
Nearly three quarters of these falls come within 1\,s of a touchdown that the affordance rates below 0.5, mostly a step into a gap, and the same holds for every policy (72 to 88\% of the falls), although such footholds make up only 4 to 12\% of all footholds.
The prediction is right in most of these cases and the policy still steps there, so future work should look at how a policy can make better use of the affordance.

\begin{table}[t]
  \centering\footnotesize\setlength{\tabcolsep}{5pt}
  \begin{tabular}{lccc}\toprule
  Falls [\%] $\uparrow$ & \setAll & \setHeld & \setHard \\ \midrule
  \rowcolor{oursrow} Drop label $\Af^\star$ (ours) & \textbf{12.3} & \textbf{14.1} & \textbf{48.2} \\
  Contact wrench cone & 5.3 & 5.2 & 15.7 \\
  Contact wrench cone, robust & 6.2 & 9.7 & 21.8 \\
  Plane fit & 5.5 & 5.1 & 12.1 \\
  \midrule
  Any foothold & 1.4 & 1.4 & 6.6 \\
  \bottomrule\end{tabular}
  \caption{\textbf{Falls after the footholds each method rates least stable,} on the 224\,k footholds of the three policies that never trained with the labels (all 34 kinds, two terrain seeds). Share of footholds followed by a fall within 1\,s, among the 5\% of footholds that each method rates least stable, and among all footholds. A higher share means the method better finds the footholds that lead to falls. The rules read the exact terrain.}
  \label{tab:supp_wholebody}
\end{table}

\section{\sole vs.\ rule-based foothold affordances}
\label{sec:supp_rules}
\begin{table*}[t]
\centering\footnotesize\setlength{\tabcolsep}{5pt}
\begin{tabular}{@{}l ccc ccc cc@{}}
\toprule
 & \multicolumn{3}{c}{Map patch (label model's input)} & \multicolumn{3}{c}{Exact terrain} & \multicolumn{2}{c}{Published threshold, exact} \\
\cmidrule(lr){2-4}\cmidrule(lr){5-7}\cmidrule(l){8-9}
Foothold test & AUROC $\uparrow$ & Rej.\ $\downarrow$ & Miss $\downarrow$ & AUROC $\uparrow$ & Rej.\ $\downarrow$ & Miss $\downarrow$ & Rej.\ $\downarrow$ & Miss $\downarrow$ \\
\midrule
Sole support $\geq$ 85\%~\cite{stumpf2014supervised} & .861 & 59 & 48 & .870 & 52 & 47 & 26 & 9.1 \\
Foothold area $\geq$ 90\%, incline~\cite{griffin2019footstep} & .817 & 85 & 30 & .836 & 83 & 27 & 7.8 & 28 \\
Sole support $>$ 75\%~\cite{yu2026ssr} & .922 & 25 & 29 & .926 & 21 & 27 & 28 & 1.8 \\
Sole points over a drop~\cite{li2026unipoint} & .789 & 88 & 37 & .850 & 82 & 27 & 12 & 24 \\
Sole points below ground~\cite{wang2025beamdojo} & .769 & 88 & 40 & .776 & 88 & 38 & 14 & 35 \\
Steppable cells under sole~\cite{grandia2023perceptive} & .873 & 74 & 29 & .890 & 69 & 25 & 27 & 12 \\
Sole in one steppable region~\cite{grandia2023perceptive} & .868 & 74 & 27 & .884 & 69 & 25 & 35 & 10 \\
Sole margin to steppable boundary~\cite{grandia2023perceptive} & .863 & 76 & 33 & .876 & 72 & 31 & 35 & 10 \\
Sole on edge mask~\cite{cheng2024extreme} & .856 & 79 & 29 & .881 & 73 & 26 & 33 & 12 \\
Edge cost, max under sole~\cite{jenelten2022tamols} & .876 & 38 & 43 & .879 & 38 & 42 & -- & -- \\
Edge cost at foot center~\cite{jenelten2022tamols} & .910 & 32 & 34 & .912 & 31 & 32 & -- & -- \\
Plane fit: slope, residual, step & .932 & 22 & 26 & .939 & 19 & 22 & 13 & 14 \\
Corners on ground, roughness, slope & .902 & 29 & 43 & .904 & 28 & 43 & -- & -- \\
Height under projected foot CoM & .948 & 24 & 17 & .956 & 20 & 14 & 12 & 11 \\
Foot CoM in support polygon & .921 & 35 & 23 & .929 & 28 & 16 & 14 & 8.6 \\
Foot CoM in polygon, sole tilts & .875 & 78 & 21 & .892 & 75 & 18 & 4.3 & 22 \\
Friction on tilted sole~\cite{ly2026tactful} & .914 & 29 & 33 & .922 & 26 & 29 & 13 & 22 \\
Contact wrench cone~\cite{caron2015stability} & .941 & 17 & 21 & .964 & 12 & 6.0 & 6.9 & 8.6 \\
Contact wrench cone, robust & .937 & 16 & 21 & .955 & 13 & 6.5 & 8.9 & 7.2 \\
Contact wrench cone, true friction/load/push & .927 & 16 & 25 & .946 & 12 & 6.2 & 10 & 6.3 \\
Geometric features fitted to drops & .941 & 27 & 18 & -- & -- & -- & -- & -- \\
\rowcolor{oursrow}
Label model (\sole, ours) & .981 & 9.1 & 4.4 & -- & -- & -- & 2.9 & 15 \\
Label model, true touchdown state & .985 & 7.1 & 3.5 & -- & -- & -- & 2.5 & 13 \\
\bottomrule
\end{tabular}
\caption{\textbf{Every foothold test} on the 1\,M held-out drops, reading the label model's map patch (4\,cm, blurred by 2\,cm) or the exact terrain. Rej.: good footholds rejected (\%) when catching 95\% of the failures. Miss: failures accepted (\%) when rejecting 10\% of the good footholds. Published threshold: the rule's own cut-off (ours: 0.5). The label model always reads the map patch. Ties are broken at random.}
\label{tab:foothold_rules_full}
\end{table*}

The label model, reading only a blurred map patch, separates good footholds from failures better than any of the twenty foothold rules of \cref{sec:exp_labels}, even when the rules read the exact terrain (\cref{tab:foothold_rules_full}, on the same 1\,M held-out drops).
We evaluate each rule twice, once on the exact terrain the foot landed on (the simulator's 2.5\,cm height field) and once on the label model's input, the $7{\times}4$ patch of the terrain map at 4\,cm, blurred by 2\,cm.
Every rule also rejects footholds where the sole would rest more than 25\,cm below the stance ground, the labels' step-down limit, since plane and support tests would otherwise accept flat pit floors.
Since the published thresholds were set for other robots and grids, we compare the rules by AUROC and at fixed error rates, and also report each rule at its published threshold.
On the exact terrain, the rules reject 12 to 88\% of the good footholds to catch 95\% of the failures, and when they may reject only 10\% of the good footholds, they let 6 to 47\% of the failures through.
At the same two operating points, the label model, reading only the map patch, rejects 9.1\% of the good footholds and lets 4.4\% of the failures through.
The strongest rule, the contact wrench cone~\cite{caron2015stability}, reaches an AUROC of 0.964 on the exact terrain, but on the label model's map patch it lets 21\% of the failures through instead of 6\%.

\textbf{Sole support.}
ViGIR~\cite{stumpf2014supervised} places the sole on the plane of the terrain normal at its center, samples it $32{\times}24$, counts contacts within 2\,cm (a point 1\,cm inside the terrain is a collision) and needs 85\%.
IHMC~\cite{griffin2019footstep} keeps the $6{\times}6$ sole samples no lower than the highest minus 15\,cm and minus their distance times $\tan 45^\circ$, and needs their convex hull to cover 90\% of the sole, with an incline of at most $45^\circ$.
SSR~\cite{yu2026ssr} needs 75\% of 2.5\,cm samples within 2\,cm of the highest (SSR does not publish this tolerance).
UniPoint~\cite{li2026unipoint} and BeamDojo~\cite{wang2025beamdojo} count $7{\times}3$ sole points more than 11\,cm below the sole's plane, or 10\,cm below the stance ground.

\textbf{Planes and edges.}
Steppable planes~\cite{grandia2023perceptive}: on a 4\,cm map with a $3{\times}3$ median filter, a cell is steppable if a $3{\times}3$ plane fit deviates by at most 2\,cm along its normal and is inclined by at most $35^\circ$.
Regions are connected steppable cells shrunk by one cell, and we score the sole's share of steppable cells, its share inside one region, and its distance to the region's boundary.
Edges: the Extreme Parkour mask~\cite{cheng2024extreme} (a height step steeper than 1.5 between cells, dilated by 5\,cm) under the sole, and the TAMOLS cost~\cite{jenelten2022tamols} $\|\nabla h\|^2 + \|\nabla h_\sigma\|^2$, the largest under the sole and at its center (TAMOLS does not publish $\sigma$, and we use 8\,cm, the best of 4, 8 and 16\,cm).

\textbf{Geometry.}
A hand-written rule counts the sole's four corners that have ground less than 10\,cm below $z_\text{ref}$ and subtracts the slope of a plane fitted to the patch and twice its largest residual.
Three tests use the foot's center of mass projected onto the terrain: the height under it, and whether it lies in the support polygon of a level or a tilting sole.
The geometric rule of \cref{tab:hold_ablation}, the plane fit in \cref{tab:foothold_rules_full}, follows geometric footstep planners~\cite{jenelten2022tamols}.
It fits a plane under the sole and compares its slope with $30^\circ$, its largest residual with 3\,cm, and its rise and drop from $z_\text{ref}$ with 0.30\,m, and sets $\Af^\star = \sigma(6(1 - r))$, with $r$ the largest of the four ratios.
In that ablation, the rule replaces the drop labels everywhere, including in the encoder's affordance head, which we retrain, while the encoder's trunk keeps the features it learned from the drop labels.
The geometric features fitted to drops in \cref{tab:foothold_rules_full} are a logistic regression over 14 standard features (plane slope, residuals, height statistics, and support under the corners and the center) and their squares, fitted to the training drops.

\textbf{Contact mechanics.}
Two tests use contact mechanics: the effective friction of a tilted sole~\cite{ly2026tactful}, and the contact wrench cone, the conditions for a stable surface contact~\cite{caron2015stability}.
For the cone, the sole settles at the tilt that puts the ankle lowest, and its contact is the part within 2\,cm of that plane (the best tolerance between 0.2 and 3\,cm on these drops).
The foothold is stable if the center of pressure (the ankle point, shifted by the push's moment about the pitch axis and by the torque of the compliant ankle) lies in the contact's convex hull, the force lies in the friction cone, the tilt is within the labels' limits ($25^\circ$ pitch, $15^\circ$ roll), and the sole rests no more than 25\,cm below $z_\text{ref}$.
We score it in three ways: at the nominal load and friction, as the probability of these conditions over the drops' ranges of load, friction and push (robust), and with each drop's own friction, load and push.
With each drop's own friction, load and push in place of the nominal values, the cone's AUROC falls to 0.946.
When rejecting 10\% of the good footholds, the label model is ahead on every kind of failure: the nominal cone accepts 20\% of the slips, 6\% of the tips and 1.5\% of the falls, and the label model 17.5\%, 4.1\% and 0.4\%.

\textbf{The rule in policy training.}
The rule that replaces the labels in \cref{tab:hold_ablation} is the plane fit of geometric footstep planners with the thresholds they use.
At these thresholds it misses about as many failures on the exact terrain as the label model does at 0.5 (14\% against 15\%), but it rejects 13\% of the good footholds against 2.9\% (\cref{tab:foothold_rules_full}).
Other thresholds cannot close this gap, since AUROC does not depend on a threshold and the plane fit ranks the held-out drops below the labels (0.939 against 0.981), and in whole-body rollouts, robots fall less than half as often after the 5\% of footholds it rates least stable as after the labels' (\cref{tab:supp_wholebody}).
Set to reject the same 10\% of good footholds, it lets 22\% of the failures through even on the exact terrain, against 4.4\% for the label model on its map patch.
The contact wrench cone comes closer on drops, though not on whole-body footholds (\cref{tab:supp_wholebody}), and only because we built our sole, our ankle's compliance and joint limits and the drops' load, friction and tilt limits into it, and tuned its contact tolerance on the same drops.
A new robot would need all of these modeled and tuned again, while the drops need only the robot's own foot and ankle model, which the simulator already has, and even so the cone lets 21\% of the failures through on the map patch that the policy reads.

\FloatBarrier

\section{Learning speed}
\label{sec:supp_speed}
\begin{figure}[t]
  \centering
  \includegraphics[width=\linewidth]{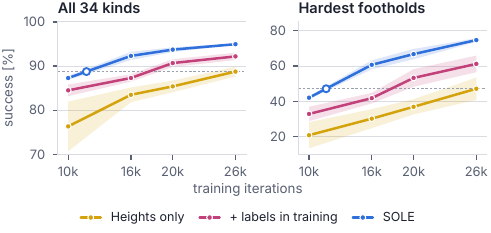}
  \caption{\textbf{Success against training iterations} on \setAll (left) and \setHard (right) under nominal dynamics, for the heights-only policy, the policy with the labels in training, and \sole (\cref{tab:hold_ablation}).
  Lines: mean of four training seeds. Bands: $\pm1$ s.d. Dotted: the final success of the heights-only policy.
  Open circles: where \sole first reaches it, after about 12\,k iterations (3.6\,h on one GPU) on both sets, interpolated between the evaluated checkpoints.}
  \label{fig:supp_speed}
\end{figure}

\Cref{fig:supp_speed} follows three policies of \cref{tab:hold_ablation} through training.
With the labels, \sole reaches the final success of the heights-only policy after 12\,k of its 26\,k iterations on both sets, 3.6 hours of training on one GPU, and the gap is widest on \setHard, where a policy without labels has to find the few good footholds by trial and error.
The labels also make training more repeatable: after 10\,k iterations, the standard deviation over training seeds on \setAll is 0.4 points for \sole and 5.6 for the heights-only policy, and at the end of training on \setHard it is 1.1 and 6.3 points.

\section{Sensors and encoder}
\label{sec:supp_sensors}
\begin{figure*}[t]
  \centering
  \includegraphics[width=\textwidth]{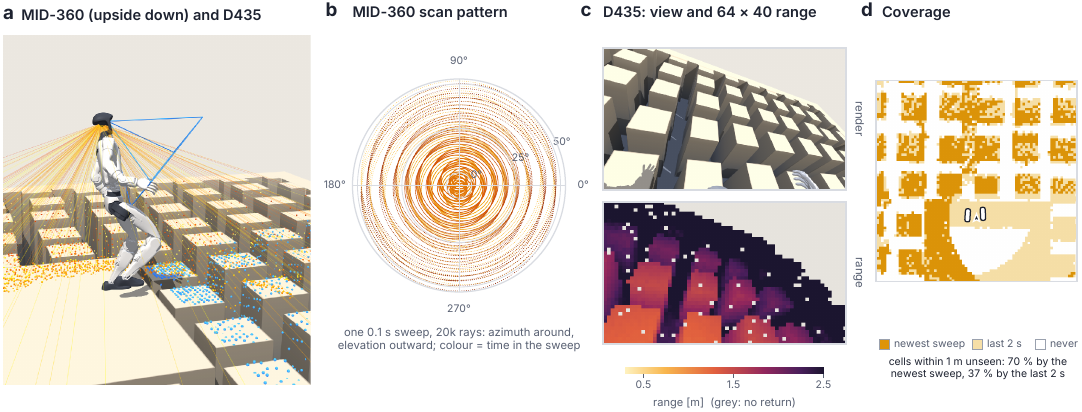}
  \caption{\textbf{Sensor model.}
  (a)~The rays of the upside-down MID-360 and the frustum of the D435 on the G1.
  (b)~The MID-360's scan pattern~\cite{wang2025omniperception}.
  (c)~The D435's view, rendered from its pose, beside the $64{\times}40$ grid of depth rays the encoder receives.
  (d)~Map cells observed by the newest sweep (dark) and by the last 2\,s of sweeps (light) around the robot's feet (outlines): within 1\,m of the robot, the newest sweep leaves 70\% of the cells unseen and the last 2\,s leave 37\%.}
  \label{fig:supp_sensors}
\end{figure*}

\begin{figure*}[t]
  \centering
  \includegraphics[width=\textwidth]{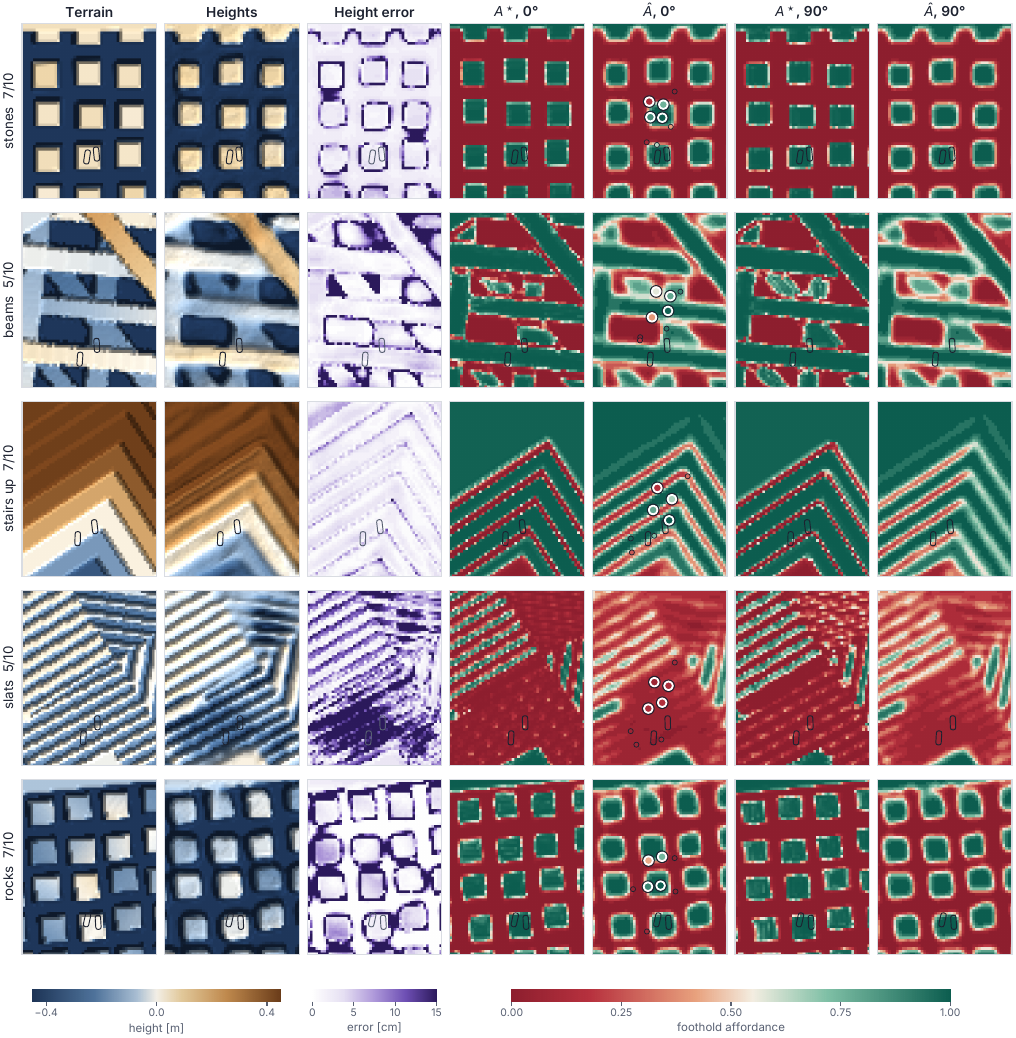}
  \caption{\textbf{Prediction against truth across terrains.}
  Each row is a kind at the given level of 10.
  Columns: the true terrain, the encoder's heights and their error, then the label $\Af^\star$ on the true terrain and the encoder's prediction $\hat\Af$, for sole yaws $0^\circ$ and $90^\circ$.
  Outlines: the robot's feet. Circles: the policy's lookups, filled with the predicted affordance.
  The affordance depends on the sole's yaw (compare the beams at $0^\circ$ and $90^\circ$), and the prediction is most conservative on slats.}
  \label{fig:supp_outputs}
\end{figure*}

\begin{figure*}[t]
  \centering
  \includegraphics[width=\textwidth]{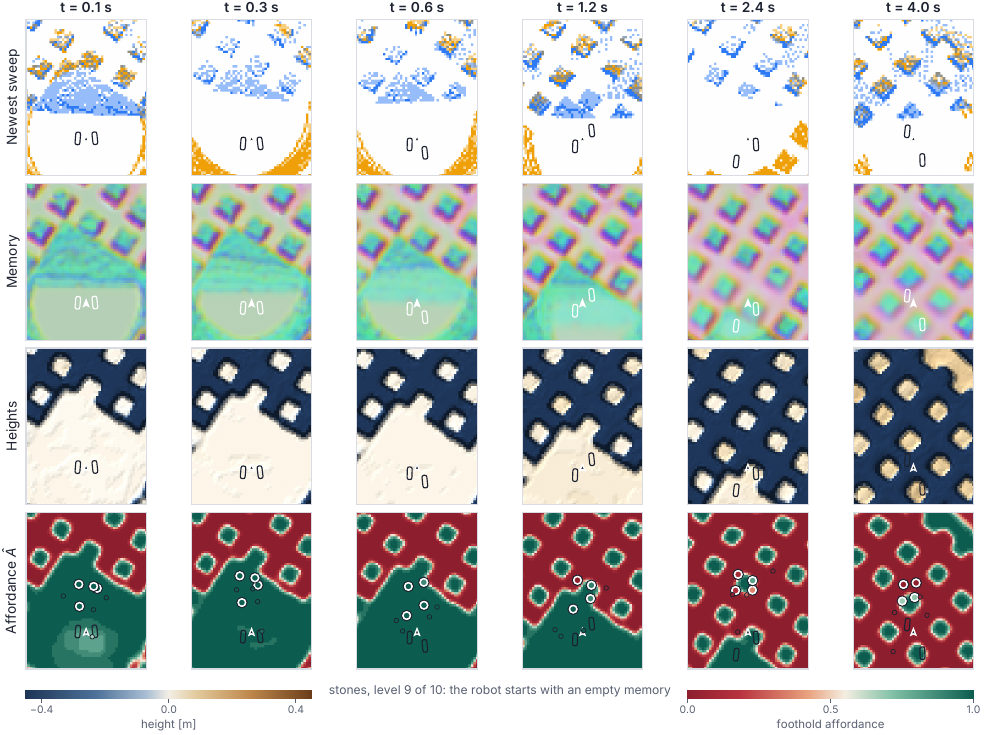}
  \caption{\textbf{Memory from a cold start} on stones, level 9 of 10.
  Rows: the returns of the newest sweep (LiDAR gold, depth blue), the encoder's memory (its first three principal components over the walk, as color), the predicted heights, and the predicted affordance with the policy's lookups (circles).
  The map follows the robot, so the terrain moves through it as the robot walks.
  The newest sweep never covers the ground around the feet (white), and the heights and the affordance there come from the memory.}
  \label{fig:supp_memory}
\end{figure*}

The encoder sees the terrain through the simulated LiDAR and depth camera of \cref{fig:supp_sensors}, and its stages are those of \cref{fig:system} (step 2).
The LiDAR casts 20{,}000 rays per 0.1\,s sweep along the MID-360's non-repetitive scan pattern, recorded in the LiDAR simulator of Omni-Perception~\cite{wang2025omniperception}.
The sensor model draws per robot: LiDAR range noise of 1--3\,cm, dropout of 0--10\%, grazing-angle losses, shadows of the arms and body, mount errors of $\pm2$\,cm and $\pm2^\circ$, residual motion during the sweep, IMU attitude bias and noise, and for the depth camera a stereo model with disparity noise, holes, edge artifacts, timestamp errors and repeated frames.
We compare the encoder's predictions with the true terrain on five terrains in \cref{fig:supp_outputs}, and show how its memory fills from a cold start in \cref{fig:supp_memory}.

\begin{figure}[!htb]
  \centering
  \includegraphics[width=\linewidth]{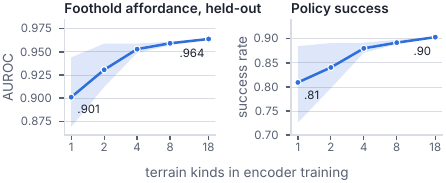}
  \caption{\textbf{Accuracy against the number of training kinds.}
  Left: AUROC of the predicted affordance on \setHeld.
  Right: success of one fixed policy reading each encoder.
  Lines: mean over the three orders. Bands: their range.}
  \label{fig:encoder_scaling}
\end{figure}

\begin{figure*}[t]
  \centering
  \includegraphics[width=\textwidth]{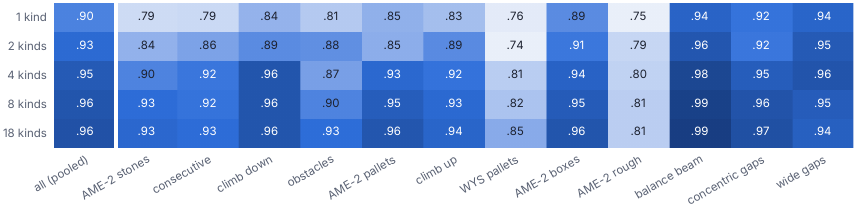}
  \caption{\textbf{Affordance AUROC per held-out kind} against the number of terrain kinds the encoder trained on (mean of the three orders). Waves is left out, since about 99.7\% of its drops hold and its AUROC rests on very few failures. It stays in the pooled number.}
  \label{fig:supp_scaling_kinds}
\end{figure*}

\textbf{Training terrain.}\label{sec:supp_scaling}
We measure how much training terrain the encoder needs (\cref{sec:exp_perception}) by putting 18 of our 21 training kinds, all but flat ground and the two mixtures, in three random orders and training an encoder on the first 1, 2, 4, 8 and 18 kinds of each order.
Most of the gain comes from the first four kinds, both in the affordance AUROC on \setHeld and in the success of the fixed policy of \cref{tab:memory} reading each encoder (\cref{fig:encoder_scaling}), and \cref{fig:supp_scaling_kinds} breaks the AUROC down by held-out kind.

\section{Encoder ablations}
\label{sec:supp_ablations}
\textbf{Setup.}
Each variant in \cref{tab:supp_variants} changes one part of the encoder trained on all 18 kinds of the scaling study, while the encoder of \sole trains on all 21.
Their affordance AUROC is measured against the outcomes of held-out drops, on which the label model reading the exact terrain reaches 0.983 on \setHeld, the ceiling for any encoder.
Everything else stays the same: the drop data, the two training stages (16\,k and 6\,k steps), the seed, and the evaluation on 8192 held-out drops per set and with the fixed policy of \cref{tab:memory} on the full benchmark (two terrain seeds), which follows the base recipe of \cref{sec:supp_details} and trains for 26\,k iterations.
Besides \setHeld, we measure the AUROC on held-out drops of two of our own terrain mixes, realistic (our base kinds with slopes, hurdles, rubble, rocks, irregular stairs and mixed bands) and complex (which adds scattered objects and patchworks of them).
Variants without memory train on single sweeps and also run without memory in the policy loop.
The stacked-sweep and point-token variants instead place the last 2\,s of sweeps with noisy odometry and produce one map per window, so we evaluate these two as perception models only.
The narrowest variant, of width 8, diverged at our learning rate of $10^{-3}$ and trains its first stage at half of it.

\textbf{Predicting the affordance directly.}
Predicting the affordance directly works better than predicting only heights and applying the label model to them.
On the same encoder, the direct output reaches an AUROC of 0.964 on \setHeld and the label model on the predicted heights 0.957, and a policy reading the direct output succeeds more often (90.3\% vs.\ 89.5\% under nominal dynamics, 85.9\% vs.\ 84.1\% under full DR).

\textbf{Architecture.}
Beyond memory and sensors (\cref{tab:memory}), \sole is robust to the encoder's architecture.
Noisy odometry in place of the encoder's own motion estimate, other input encodings (per-cell height statistics, PointPillars~\cite{lang2019pointpillars}), other backbones (a CNN over stacked sweeps, attention over point tokens~\cite{li2026unipoint}) and half the width stay within 0.011 AUROC of our encoder on \setHeld, and those that run in the policy loop stay within one point of its success.
Only the narrowest encoder, of width 8, loses accuracy, with a height error of 9.1 instead of 5.7\,cm.

\textbf{Memory length.}
Evaluated on shorter and longer histories than the 2\,s they train with, the encoders with memory gain accuracy up to 2\,s, and 4\,s adds little (\cref{tab:supp_memory}).
LiDAR alone gains the most from memory, since one sweep covers little of the ground (\cref{fig:supp_sensors}d).

\begin{table*}[t]
  \centering\footnotesize\setlength{\tabcolsep}{3.5pt}
  \begin{tabular}{@{}llrccccccc@{}}
\toprule
 & & & \multicolumn{3}{c}{AUROC $\uparrow$} & Height err. & \multicolumn{3}{c}{Success [\%] $\uparrow$} \\
\cmidrule(lr){4-6}\cmidrule(l){8-10}
Group & Variant & Params & \setHeld & complex & realistic & [cm] $\downarrow$ & nominal & light DR & full DR \\
\midrule
\rowcolor{oursrow}
\sole (ours) & LiDAR + depth, 2\,s ConvGRU memory, width 32 & 0.69\,M & .964 & .944 & .943 & 5.7 & 90.3 & 88.2 & 85.9 \\
\midrule
Memory & no memory & 0.57\,M & .945 & .915 & .916 & 8.1 & 84.9 & 84.3 & 80.2 \\
 & no memory, LiDAR only & 0.57\,M & .883 & .834 & .836 & 9.6 & 75.0 & 73.7 & 72.1 \\
 & no memory, depth only & 0.57\,M & .940 & .909 & .911 & 10.8 & 84.2 & 81.9 & 79.8 \\
\midrule
Sensors & LiDAR only & 0.69\,M & .942 & .909 & .912 & 7.0 & 88.7 & 86.9 & 83.5 \\
 & depth only & 0.69\,M & .961 & .936 & .936 & 7.6 & 88.9 & 87.9 & 84.5 \\
\midrule
Motion & noisy odometry instead of the motion head & 0.57\,M & .966 & .943 & .942 & 5.5 & 89.5 & 87.9 & 84.9 \\
\midrule
Backbone & 2\,s of sweeps stacked by odometry, CNN U-Net & 0.49\,M & .963 & .937 & .930 & 6.1 & -- & -- & -- \\
 & attention over point tokens of the same window & 0.59\,M & .953 & .915 & .904 & 6.7 & -- & -- & -- \\
\midrule
Input & per-cell height statistics & 0.67\,M & .964 & .942 & .943 & 5.7 & 90.5 & 88.3 & 85.5 \\
 & PointPillars & 0.68\,M & .964 & .942 & .943 & 5.5 & 90.3 & 89.0 & 86.1 \\
\midrule
Size & width 8 (stage-1 learning rate $5{\times}10^{-4}$) & 0.16\,M & .941 & .892 & .877 & 9.1 & 88.1 & 86.3 & 83.7 \\
 & width 16 & 0.27\,M & .961 & .933 & .932 & 6.5 & 89.7 & 87.8 & 85.1 \\
 & 2-level U-Net & 0.32\,M & .964 & .938 & .938 & 6.0 & 89.3 & 89.8 & 85.1 \\
 & width 64 & 2.34\,M & .967 & .946 & .947 & 5.3 & 89.8 & 88.9 & 85.9 \\
\bottomrule
\end{tabular}

  \caption{\textbf{Every encoder variant.} Affordance AUROC on held-out drops on \setHeld and on our complex and realistic sets, height error within 1\,m of the robot on \setHeld, and success of the fixed policy reading each encoder under nominal dynamics, light DR and full DR (\cref{sec:supp_bench}). This policy follows the base recipe of \cref{sec:supp_details}, so its success is below that of \sole in \cref{tab:bench}.}
  \label{tab:supp_variants}
\end{table*}

\begin{table*}[t]
  \centering\footnotesize\setlength{\tabcolsep}{3pt}
  \begin{tabular}{@{}lcccccc@{}}
\toprule
& \multicolumn{6}{c}{History, AUROC $\uparrow$ / height err.\ [cm] $\downarrow$} \\ \cmidrule(l){2-7}
Sensors & 0.1\,s & 0.2\,s & 0.5\,s & 1\,s & 2\,s & 4\,s \\
\midrule
L+D & .945\,/\,8.5 & .955\,/\,8.2 & .958\,/\,7.2 & .961\,/\,6.3 & .964\,/\,5.7 & .963\,/\,5.6 \\
D & .943\,/\,11.0 & .948\,/\,10.6 & .958\,/\,9.6 & .960\,/\,8.4 & .961\,/\,7.6 & .963\,/\,7.4 \\
L & .878\,/\,10.4 & .890\,/\,10.1 & .907\,/\,9.0 & .928\,/\,8.0 & .942\,/\,7.0 & .946\,/\,6.8 \\
\bottomrule
\end{tabular}

  \caption{\textbf{How much memory.} Affordance AUROC on \setHeld and height error within 1\,m of the encoders with memory, with LiDAR and depth (L+D), depth alone (D) and LiDAR alone (L), trained with 2\,s of history and evaluated with the given history (sweeps 0.1\,s apart).}
  \label{tab:supp_memory}
\end{table*}

\textbf{Elevation map.}
The mapper of \cref{tab:memory} is the GPU elevation mapper~\cite{miki2022elevation}, which we run on the same validation walks, sweeps and sensor noise as our encoders, with its public implementation, default parameters and update schedule.
We change only one setting and turn off its overlap clearance, a multi-floor setting that erases every cell more than 2\,m below the sensor, which on the G1's head is any pit deeper than about 0.8\,m.
Its poses are either perfect, as in \cref{tab:memory}, or the noisy odometry of \cref{tab:supp_variants}.
We apply our label model to four versions of its map: the raw elevation with unobserved cells at the stance height or as a pit, its inpainted layer, and its minimum-filter layer.
The minimum-filter layer is the best for every sensor setup, and we report it in \cref{tab:supp_emap}.
The mapper is also slower than our encoder: per 0.1\,s on a laptop GPU (RTX 5070 Ti), fusing one LiDAR sweep and one depth frame takes 3.8\,ms and its minimum-filter layer 1.8\,ms more, while our encoder takes 1.9\,ms on the GPU plus 0.9\,ms on the CPU to count points into voxels.

\begin{table}[!htb]
  \centering\footnotesize\setlength{\tabcolsep}{2.5pt}
  \begin{tabular}{@{}llccccc@{}}
\toprule
 & & \multicolumn{3}{c}{AUROC $\uparrow$} & Height err. & Observed \\
\cmidrule(lr){3-5}
Sensors & Pose & \setHeld & complex & realistic & [cm] $\downarrow$ & [\%] $\uparrow$ \\
\midrule
L+D & noisy & .877 & .851 & .857 & 9.4 & 87 \\
 & perfect & .889 & .869 & .868 & 8.8 & 87 \\
D & noisy & .882 & .852 & .858 & 11.4 & 77 \\
 & perfect & .893 & .863 & .869 & 10.8 & 77 \\
L & noisy & .755 & .711 & .711 & 11.4 & 75 \\
 & perfect & .777 & .725 & .733 & 10.7 & 74 \\
\bottomrule
\end{tabular}

  \caption{\textbf{The elevation mapper on our validation walks,} with LiDAR and depth (L+D), depth alone (D) and LiDAR alone (L), its minimum-filter layer and noisy or perfect poses: AUROC of the label model on its heights, height error within 1\,m of the robot on \setHeld, and the share of cells within 1\,m that its raw map has observed.}
  \label{tab:supp_emap}
\end{table}

\section{Benchmark}
\label{sec:supp_bench}
\begin{figure*}[t]
  \centering
  \includegraphics[width=\textwidth]{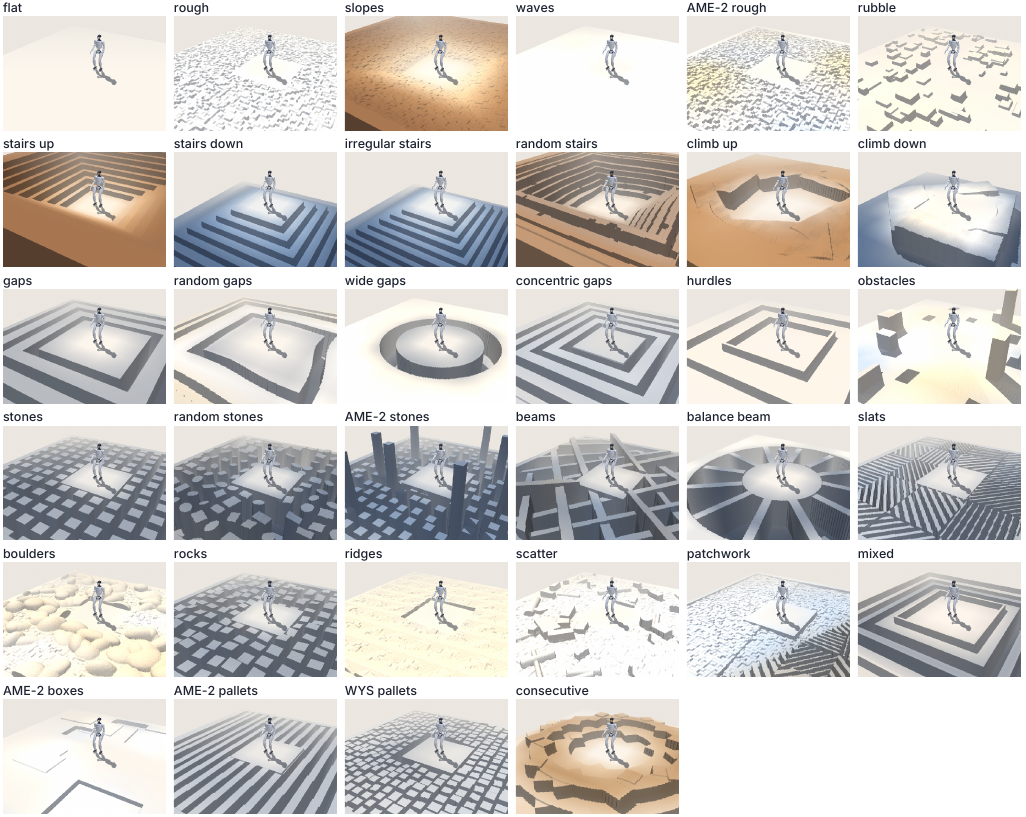}
  \caption{\textbf{All 34 benchmark terrain kinds} at level 7 of 10, with the G1 for scale. \Cref{tab:supp_levels} marks the held-out kinds and the kinds of \setHard.}
  \label{fig:supp_terrains}
\end{figure*}

The benchmark has 34 terrain kinds (\cref{fig:supp_terrains}), and each kind's generator scales its parameters from the easiest to the hardest of 10 difficulty levels (\cref{tab:supp_levels}).
Our terrain code builds AME-2's kinds into this common benchmark from AME-2's G1 parameters, so every method runs on the same terrain instances.
These kinds differ from AME-2's own terrain in three ways: wide gaps reach 0.8\,m rather than 1.2\,m, edges are placed farther from the start, and the balance beam is built as 12 spokes over a ring-shaped pit.

\textbf{The \setHard set.}
\setHard is levels 9 and 10 of the 12 foothold-critical kinds: stones, random stones, AME-2 stones, rocks, beams, the balance beam, slats, WYS pallets, AME-2 pallets, climb up, climb down and hurdles.
The benchmark runs 8 robots per cell on each of two terrain seeds, 384 episodes per policy on \setHard.
To make sure that the differences there are not noise, we rerun \setHard with 64 robots per cell, 3072 episodes per policy, for every training seed of \cref{tab:hold_ablation} and for the AME-2 student.
\sole reaches 73.6\,$\pm$\,0.6\%, the heights-only policy 47.5\,$\pm$\,4.8\% and the policy with the geometric rule 51.9\,$\pm$\,2.1\% (mean\,$\pm$\,s.d.\ over four training seeds), within about one point of \cref{tab:hold_ablation}, and the AME-2 student, a single checkpoint, reaches 49.3\% against 51.0\% in \cref{tab:bench}.
With 3072 episodes, the 95\% confidence interval of a success rate is about $\pm$1.6 points, and the gaps between these policies are far larger than both this interval and the spread between training seeds.

\begin{table*}[t]
  \centering\footnotesize
  \begin{tabular}{@{}llp{6.6cm}p{2.55cm}p{2.85cm}@{}}
\toprule
Family & Terrain & What changes with difficulty & Easiest ($d{=}0$) & Hardest ($d{=}1$) \\
\midrule
Rough & Flat & Nothing (level ground) & -- & -- \\
 & Rough & Height noise (10\,cm blocks) & $\pm$1\,cm & $\pm$5\,cm \\
 & Slopes & Ramp angle, up or down (2.7\,m long) / noise on it & 5$^\circ$ / 0 & 25$^\circ$ / $\pm$2\,cm \\
 & Waves$^\dagger$ & Wave height (7.5\,m wavelength) & $\pm$5\,cm & $\pm$25\,cm \\
 & AME-2 rough$^\dagger$ & Undulation slope / block noise (10\,cm blocks) & 0$^\circ$ / 0 & 20$^\circ$ / $\pm$8\,cm \\
 & Rubble & Box height (0.15--0.6\,m boxes, 2 per m$^2$) & 1--4\,cm & 7--22\,cm \\
 & Ridges & Ridge height / wavelength & 2--3\,cm / 0.8--1.4\,m & 12--20\,cm / 0.4--0.8\,m \\
\midrule
Stairs & Stairs up & Riser height (treads 0.28--0.40\,m) & 4\,cm & 26\,cm \\
 & Stairs down & Riser height (treads 0.28--0.40\,m) & 4\,cm & 26\,cm \\
 & Irregular stairs & Riser / tread, drawn per step & 4--8\,cm / 0.32--0.40\,m & 16--30\,cm / 0.20--0.28\,m \\
 & Random stairs & Riser / tread, drawn per step & 3--8\,cm / 0.32--0.40\,m & 12--30\,cm / 0.20--0.28\,m \\
 & & Reversed steps / tread tilt & 0 / 0$^\circ$ & 15\% / $\pm$6$^\circ$ \\
\midrule
Climbs, & Climb up$^{\dagger\ast}$ & Ledge height (2.5\,m out) / yaw of its edge boxes & 10\,cm / 0$^\circ$ & 65\,cm / $\pm$45$^\circ$ \\
drops & Climb down$^{\dagger\ast}$ & Drop height (1.6\,m out) / yaw of its edge boxes & 20\,cm / 0$^\circ$ & 88\,cm / $\pm$45$^\circ$ \\
 & Consecutive$^\dagger$ & Height of each step (two up, then two down) & 5\,cm & 35\,cm \\
 & AME-2 boxes$^\dagger$ & Largest raise or sink of a box (0.8--2\,m boxes) & $\pm$5\,cm & $\pm$30\,cm \\
\midrule
Gaps & Gaps & Gap width (0.5--1\,m of ground between gaps) & 8\,cm & 55\,cm \\
 & Random gaps & Gap width / ledge width & 3--8\,cm / 0.5--1\,m & 22--55\,cm / 0.25--1\,m \\
 & & Height step between ledges & 0 & $\pm$15\,cm \\
 & Wide gaps$^\dagger$ & Gap width (1.6\,m out) / far side up or down & 18\,cm / $\pm$4.5\,cm & 80\,cm / $\pm$20\,cm \\
 & Concentric gaps$^\dagger$ & Gap width / ring width & 20\,cm / 0.6\,m & 35\,cm / 0.3\,m \\
\midrule
Obstacles & Hurdles$^\ast$ & Bar height (8--15\,cm thick, 0.8--1.4\,m apart) & 5\,cm & 30\,cm \\
 & Obstacles$^\dagger$ & Posts and holes per m$^2$ (0.2--2\,m tall or deep) & 0 & 0.5 \\
 & & Undulation slope & 0$^\circ$ & 20$^\circ$ \\
 & Boulders & Boulder height / radius & 3--8\,cm / 0.35--0.7\,m & 14--35\,cm / 0.15--0.45\,m \\
 & & Share of tiles over a pit / pit depth & 10\% / 0.2\,m & 60\% / 1\,m \\
 & Scatter & Object height (boxes, ramps, logs, posts) & 2--6\,cm & 9--30\,cm \\
 & & Objects per m$^2$ / hole depth & 0.3 / 10\,cm & 1.0 / 40\,cm \\
\midrule
Sparse & Stones$^\ast$ & Stone side / gap & 0.60\,m / 4\,cm & 0.25\,m / 35\,cm \\
footholds & & Height / position jitter & 0 / 0 & $\pm$4\,cm / $\pm$5\,cm \\
 & Random stones$^\ast$ & Stone side (each side $\times$0.7--1.3) / gap & 0.60\,m / 4\,cm & 0.25\,m / 35\,cm \\
 & & Height spread / tilt & $\pm$2\,cm / 0$^\circ$ & $\pm$12\,cm / $\pm$20$^\circ$ \\
 & & Missing stones / tiles of pegs (stones $\times$0.5--0.8) & 0 / 0 & 12\% / 30\% \\
 & AME-2 stones$^{\dagger\ast}$ & Stone side / mean gap & 0.55\,m / 16\,cm & 0.17\,m / 24\,cm \\
 & & Height spread & $\pm$1\,cm & $\pm$6\,cm \\
 & Rocks$^\ast$ & Rock side / gap & 0.55\,m / 5\,cm & 0.30\,m / 25\,cm \\
 & & Height spread / top tilt & $\pm$2\,cm / 0$^\circ$ & $\pm$15\,cm / $\pm$15$^\circ$ \\
 & Beams$^\ast$ & Beam width / spacing & 0.45\,m / 0.6--0.9\,m & 0.15\,m / 0.8--1.4\,m \\
 & & Height spread / slope & 0 / 0$^\circ$ & $\pm$15\,cm / $\pm$10$^\circ$ \\
 & Balance beam$^{\dagger\ast}$ & Beam width / yaw, pitch, roll (12 beams, 1.9\,m pit) & 0.50\,m / 0$^\circ$ & 0.17\,m / $\pm$5$^\circ$ \\
 & Slats$^\ast$ & Gap between slats (10--20\,cm wide) / block height & 5\,cm / 0 & 12--20\,cm / $\pm$10\,cm \\
\midrule
Pallets, & WYS pallets$^{\dagger\ast}$ & Pallet cell side (cells 5\,cm apart) & 0.25--0.5\,m & 0.25\,m \\
mixed & AME-2 pallets$^{\dagger\ast}$ & Slat width / gap / height spread & 0.40\,m / 16\,cm / 0 & 0.16\,m / 24\,cm / $\pm$10\,cm \\
 & Patchwork & \multicolumn{3}{p{12.8cm}@{}}{3--7 regions, each rough, random stones, beams, boulders, slats, ridges or scatter at 0.6--1$\times$ the tile's difficulty; each region raised or lowered by up to 20\,cm at the hardest (0 at the easiest)} \\
 & Mixed & \multicolumn{3}{p{12.8cm}@{}}{Square bands 0.5--1\,m wide, each flat or a curb, slope, ditch, row of stones, hurdle or rubble sized as those kinds at the tile's difficulty (curbs 5\,cm easiest, 22\,cm hardest)} \\
\bottomrule
\end{tabular}

  \caption{\textbf{Terrain parameters at the easiest and the hardest difficulty.}
  Level $l$ of 10 draws its difficulty $d$ uniformly from $[(l-1)/10,\, l/10)$, and every parameter is interpolated linearly in $d$.
  Where a range is given, each tile or element draws from it. $^\dagger$Held out from training. $^\ast$Foothold-critical: its levels 9 and 10 form \setHard.}
  \label{tab:supp_levels}
\end{table*}

\textbf{Dynamics randomization.}
Matched DR follows AME-2's training ranges as far as our simulator reproduces them: gains ${\times}0.85$--$1.15$, $-1$ to $+3$\,kg on the torso, actuator delays of 0 or 5\,ms, no pushes, and a friction of 1.0.
Full DR is the training randomization of \cref{tab:supp_train}, and light DR scales joint stiffness by 0.85--1.15, adds up to 2.5\,kg to the torso and delays actions by up to 20\,ms, without pushes.
Under matched DR, each part of \sole in \cref{tab:hold_ablation} still adds to the one before it, from 88.1\% to 94.2\% on \setAll and from 44.5\% to 70.1\% on \setHard, and the geometric rule reaches 50.1\% on \setHard.

\textbf{Baselines.}
Since no G1 student of AME-2 was released, we distill the AME-2+TAGA student of our tables from the released teacher with AME-2's code and the settings of its paper~\cite{zhang2026agile} for 40\,k iterations, and train its mapping model, which was not released either, as the paper describes.
The AME-2 teachers read the true terrain, or our encoder's map together with a state estimate of their base velocity.
For WYS, each robot runs its own GPU elevation mapper~\cite{miki2022elevation} on the same simulated sensors.
The mapper fuses each sweep at the pose of the state estimate, whose error accumulates over the episode, and WYS reads its minimum-filter layer 1 to 4 control steps later.
We train Gallant with its released code in its own simulator and run it with its two torso LiDARs and a goal 5.5\,m ahead.
RPL, a released G1 student distilled from terrain experts, reads two torso depth cameras, and we run its released checkpoint, trained on stairs, stones and slopes, with its own cameras and depth processing.
Hiking in the Wild is retrained on our training terrain with its released code.
Since its G1 sole is 2.3\,cm thicker than ours, we evaluate it with its own foot, while all other policies use our foot model.
To check that our simulator does not disadvantage it, we also run its final checkpoint in its own simulator, where it scores 64.8\% on the kinds and levels of our benchmark, close to the 63.6\% it scores in ours.

\textbf{AME-2 teacher on our terrain.}
We retrain the released G1 teacher of AME-2 with its configuration, rewards, curricula and PPO settings (goal commands, 4 GPUs with 16{,}000 robots each) on our 21 training kinds at 10 levels, built by our terrain code.
Our terrain requires two changes.
Its goals come from Isaac Lab's flat-patch sampler, which we run on our tiles with the setting that AME-2 uses for most of its terrain kinds, and since our tiles are 8\,m long instead of 12\,m, its curriculum demotes a robot that ends more than 2.67\,m from its goal instead of 4\,m.
The 13 kinds of \setHeld are held out for it as for us.

\textbf{DeFM baselines.}
DeFM~\cite{patel2026defm} provides depth encoders pretrained on robot depth images, and we use its ResNet-50 (26.2\,M parameters, about 37 times our encoder's 0.7\,M), kept frozen.
Both DeFM policies read only the simulated head depth camera, with the sensor model and latency of our encoder, and train with our trainer and rewards, without the labels' termination or potential field.
The frame-stack policy reads the P5 features ($3{\times}5{\times}256$) of a $96{\times}160$ depth image for each of the last 20 frames (2\,s), which a small MLP shared across frames ($3840{\to}256{\to}64$), trained with the policy, compresses to 64 values per frame.
The memory variant paints the P3 features onto the depth points and lifts them into our encoder's bird's-eye-view grid, whose ConvGRU memory and U-Net then train like ours, but on heights and ego-motion only, and its policy reads these heights as our heights-only policy does.

\begin{table}[t]
  \centering\footnotesize\setlength{\tabcolsep}{1.5pt}
  \newlength{\mvtabw}\setlength{\mvtabw}{1.2\linewidth}
  \newcommand{\stubhead}[1]{\multicolumn{1}{@{}r}{#1\enspace}}
  \newlength{\mvstubw}\settowidth{\mvstubw}{\quad AME-2+TAGA student}
  \newlength{\mvcw}
  \newcommand{\grp}[2]{\multicolumn{#1}{@{}l}{\textit{#2}} \\}
  \resizebox{\linewidth}{!}{\begin{minipage}{\mvtabw}\centering
  \setlength{\mvcw}{\dimexpr(\mvtabw-\mvstubw-48pt-16\tabcolsep)/6\relax}
  \begin{tabular}{@{}l*{6}{w{c}{\mvcw}}w{c}{24pt}w{c}{24pt}@{}}
  \toprule
  \textbf{Escalators} & \multicolumn{2}{c}{up, with} & \multicolumn{2}{c}{up, against} & \multicolumn{2}{c}{down, with} & & \\
  \cmidrule(lr){2-3}\cmidrule(lr){4-5}\cmidrule(lr){6-7}
  \stubhead{speed [m/s]} & 0.5 & 0.75 & 0.3 & 0.5 & 0.5 & 0.75 & all $\uparrow$ & tread $\downarrow$ \\
  \midrule
  \grp{9}{WYS on our onboard map}
  \quad WYS (our map) & \textbf{100.0} & \textbf{100.0} & \textbf{100.0} & \textbf{100.0} & \textbf{100.0} & \textbf{100.0} & \textbf{100.0} & \textbf{4.2} \\
  \midrule
  \grp{9}{Complete systems on onboard sensors}
  \quad AME-2+TAGA student & 70.0 & 76.7 & 60.0 & 30.0 & 43.3 & 13.3 & 48.9 & 7.2 \\
  \quad WYS (elevation map) & 93.3 & 96.7 & 93.3 & 83.3 & \textbf{100.0} & \textbf{100.0} & 94.4 & 5.0 \\
  \quad Gallant & 23.3 & 23.3 & 13.3 & 6.7 & 50.0 & 76.7 & 32.2 & -- \\
  \quad \sole (zero-shot) & 91.1 & 58.9 & 94.4 & 85.6 & 92.2 & 71.1 & 82.2 & 19.3 \\
  \rowcolor{oursrow} \quad \sole (fine-tuned) & \textbf{100.0} & 85.6 & \textbf{100.0} & \textbf{100.0} & 97.8 & \textbf{100.0} & 97.2 & 4.8 \\
  \end{tabular}\\[1pt]
  \setlength{\mvcw}{\dimexpr(\mvtabw-\mvstubw-24pt-12\tabcolsep)/5\relax}
  \begin{tabular}{@{}l*{5}{w{c}{\mvcw}}w{c}{24pt}@{}}
  \midrule[\heavyrulewidth]
  \textbf{Pallets over a pit} & & \multicolumn{3}{c}{with the robot} & toward it & \\
  \cmidrule(lr){3-5}\cmidrule(lr){6-6}
  \stubhead{speed [m/s]} & still & 0.3 & 0.5 & 0.75 & 0.3 & moving $\uparrow$ \\
  \midrule
  \grp{7}{WYS on our onboard map}
  \quad WYS (our map) & \textbf{100.0} & \textbf{86.7} & 56.7 & 20.0 & 13.3 & 44.2 \\
  \midrule
  \grp{7}{Complete systems on onboard sensors}
  \quad AME-2+TAGA student & 40.0 & 23.3 & 13.3 & 36.7 & 6.7 & 20.0 \\
  \quad WYS (elevation map) & 96.7 & 10.0 & 0.0 & 0.0 & 0.0 & 2.5 \\
  \quad Gallant & 3.3 & 10.0 & 6.7 & 10.0 & 0.0 & 6.7 \\
  \quad \sole (zero-shot) & \textbf{100.0} & \textbf{86.7} & 60.0 & \textbf{66.7} & 86.7 & 75.0 \\
  \rowcolor{oursrow} \quad \sole (fine-tuned) & \textbf{100.0} & 85.6 & \textbf{68.9} & 60.0 & \textbf{90.0} & \textbf{76.1} \\
  \bottomrule
  \end{tabular}
  \end{minipage}}
  \caption{\textbf{Moving terrain.} Success rate (\%) over 30 trials per condition.
  Top: escalators, walking up or down with the steps or up against them at the given escalator speed. \emph{All} pools the six conditions, and \emph{tread} is the height error on the moving treads [cm] walking up at 0.5 and 0.75\,m/s.
  Bottom: pallets over a pit that stand still, move with the robot or move toward it. \emph{Moving} pools the four moving conditions.
  \sole is the mean over three training seeds (zero-shot pallets: 10 trials per seed). \sole (zero-shot) reads the encoder trained on static terrain only, and \sole (fine-tuned) and WYS on our map read the encoder fine-tuned on moving scenes. Bold marks the best result per column.}
  \label{tab:supp_moving}
\end{table}

\section{Moving terrain}
\label{sec:supp_moving}
\begin{figure}[t]
  \centering
  \includegraphics[width=0.72\linewidth]{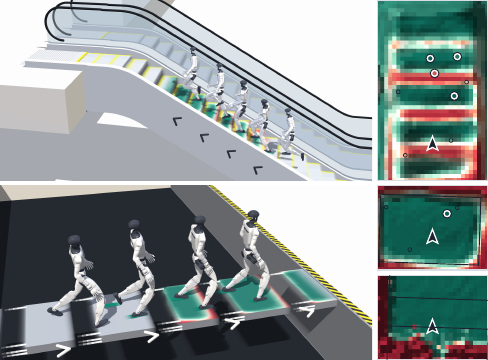}
  \caption{\textbf{Moving terrain.}
  The policy walks up a 30$^\circ$ escalator (top) and crosses pallets over a 1\,m pit (bottom), both moving at 0.5\,m/s.
  Right: the affordance at one instant from our encoder fine-tuned on moving scenes (top two), and from the label model on an elevation map~\cite{miki2022elevation} built from the same sensors (bottom), which shows the gap as floor and a pallet that moved in as a pit.
  Outlines mark the true pallets, arrows the robot and circles the policy's lookups.}
  \label{fig:moving}
\end{figure}

We test the encoder on terrain that moves, in two scenes no policy trained on (\cref{fig:moving}).
The escalators rise 3\,m at $30^\circ$ with 0.20\,m steps between 1\,m balustrades, and in the second scene eight pallets of 0.50--0.68\,m, with gaps of 0.29--0.37\,m, cross a pit 5\,m long and 1\,m deep, moving with the robot at up to 0.75\,m/s or toward it at 0.3\,m/s.
All trials run in MuJoCo with the exported networks and simulated sensors, 30 per condition and policy with varied start times, lateral positions and seeds, and \sole runs with three seeds, of which we report the mean.
Velocity-commanded policies walk at 0.7\,m/s relative to the surface under them, and those that read their base velocity (WYS) get it relative to that surface, as leg odometry measures it, while goal-commanded policies (the AME-2 student and Gallant) get goals ahead along the escalator or across the pit.
The elevation map~\cite{miki2022elevation} is registered with a LiDAR-inertial pose estimate.

On the robot (\cref{tab:hw}), \sole already walks the running escalator zero-shot, with the encoder trained on static terrain only.
In these simulated trials, we also test how cheaply the encoder adapts to moving terrain (\cref{sec:exp_perception}) by fine-tuning only the encoder, for 2\,k steps (16 minutes on one RTX PRO 6000) on 25\% moving scenes and 75\% static terrain, with a learning rate of $3{\times}10^{-4}$ that decays on a cosine schedule.
Without retraining the policy, this raises the share of escalator trials that \sole completes from 82\% to 97\%.
\Cref{tab:supp_moving} reports \sole with both encoders. On the pallets, the encoder trained on static terrain already lets \sole cross in 75\% of the moving trials, about as often as the fine-tuned one, while on the escalators the fine-tuning matters.

Our map also improves a policy that never trained with it.
On the escalators (\cref{tab:supp_moving}, top), WYS completes every trial on our map and 94\% on the elevation map, and over the moving pallets (\cref{tab:supp_moving}, bottom) the difference is much larger.
Since an elevation map assumes that the terrain is static, it shows 63--99\% of the gap cells within 1\,m ahead as walkable, while our encoder shows 10--31\% (6\% and at most 1\% when the pallets stand still).
As a result, WYS crosses in 2.5\% of the moving trials on the elevation map and in 44\% on our map, and \sole, which also reads the affordance, crosses in 76\%.

\section{Deployment}
\label{sec:supp_timing}
\begin{figure*}[t]
  \centering
  \includegraphics[width=\textwidth]{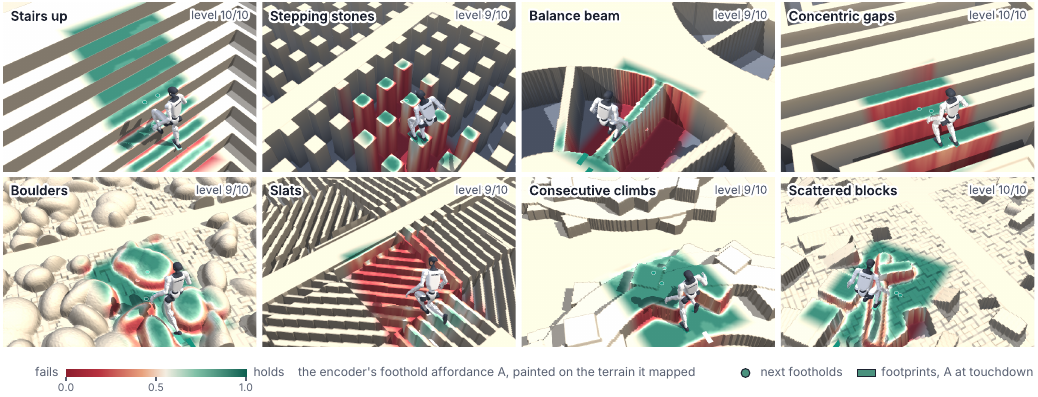}
  \caption{\textbf{The deployable chain in a second simulator.}
  The exported encoder and policy run in MuJoCo, with simulated MID-360 and D435, on eight of the hardest levels (9--10 of 10).
  Color: the encoder's affordance, painted on the terrain it mapped. Circles: the policy's next footholds. Footprints: the affordance at touchdown.}
  \label{fig:gallery}
\end{figure*}

Each robot's Jetson Orin NX runs the encoder with TensorRT and the policy in real time (\cref{tab:supp_timing}), and the age of the map when the policy first reads it, at most 150\,ms, stays within the 20 to 160\,ms drawn in training.
Over all runs of the deployed policy on two G1s, 37 minutes under policy control of which 15 were spent walking, the encoder built 21{,}950 maps from a median of 11{,}300 LiDAR returns and 2{,}400 depth points each, without dropping any.
A low-level control process sends the policy's joint targets to the motors at 500\,Hz and repeats the latest target between policy steps, so after a late step the motors keep tracking the previous one.
It switches the motors to damping only if no new target arrives for 60\,ms, which is longer than any gap in these runs.
The exported encoder and policy also run in MuJoCo, a second simulator, with the same sensor models (\cref{fig:gallery}).

\begin{table}[t]
  \centering\footnotesize
  \begin{tabular}{@{}lrrr@{}}
  \toprule
  & median & p99 & max \\
  \midrule
  \multicolumn{4}{@{}l}{\emph{Per map}} \\
  LiDAR sweep period & 100.0 & 101.1 & 106.1 \\
  Encoder (TensorRT) & 10.7 & 15.3 & 35.8 \\
  Map ready after its sweep ends & 46.1 & 59.9 & 142.3 \\
  \midrule
  \multicolumn{4}{@{}l}{\emph{Policy loop (50\,Hz)}} \\
  Policy step & 2.9 & 13.5 & 21.5 \\
  Map age when the policy first reads it & 51.2 & 108.6 & 149.7 \\
  Longest gap between joint targets in 10\,s & 31.3 & -- & 52.8 \\
  \bottomrule
  \end{tabular}
  \caption{\textbf{Onboard timing} of the deployed policy on two G1s [ms]. Per map: over all 21{,}950 maps. Policy loop: from the summaries the robot logs every 10\,s (median of the 10\,s medians, worst 10\,s 99th percentile, worst maximum).}
  \label{tab:supp_timing}
\end{table}

\section{Implementation details}
\label{sec:supp_details}

\textbf{Encoder.}
Points are counted into $80{\times}80$ cells of 4\,cm ($x \in [-1.0, 2.2]$\,m, $y \in [-1.6, 1.6]$\,m) and 40 height bins of 5\,cm, as $\log(1 + n)$.
A two-layer convolutional stem feeds a ConvGRU memory with 32 channels.
A motion head predicts the robot's motion between sweeps (\cref{sec:encoder}) from the warped memory and the new sweep, starting from the gyroscope's yaw and refining it twice, and the memory is warped by this motion.
A three-level U-Net (32, 64, 128 channels) decodes 32 features per cell.
A $1{\times}1$ head gives the height and its log-variance, and an MLP on the features, the touchdown state and the sole yaw gives the affordance logit.
The policy reads the standard deviation $\sigma$, which training scales by a random factor per episode so that the policy stays robust to a miscalibrated uncertainty.
The loss is $L = L_h + 0.1\,L_\sigma + L_\Af + 0.1\,L_\text{motion}$: smooth-$\ell_1$ on heights, a Gaussian likelihood for the log-variance with the mean detached, binary cross-entropy to the label model on the true terrain, and smooth-$\ell_1$ on the motion.
Each step renders 2\,s walks (20 sweeps) for 32 robots, centered on drop sites, on edges or on random standable points, and all 20 sweeps are supervised.
Training runs 16\,k steps and then 6\,k steps in which the robot also moves during each 0.1\,s sweep (AdamW, learning rate $3{\times}10^{-4}$ for the second stage, cosine schedule).

\textbf{Policy.}
The policy reads 252 values from the map and the command: at each of the 8 lookups its position and the glimpse's five heights, blurred height, $\sigma$ and coverage, the 84 values of each touchdown patch, the command and the map age $\tau_t$.
An MLP of 512 and 256 units compresses them to 32 values, and the main MLP of 1024, 512 and 256 units (1.92\,M parameters) reads these with 0.2\,s of proprioception.
The action scale of joint $j$ is $\alpha_j = 0.25\,\tau_j^{\max}/k_{p,j}$, with $\tau_j^{\max}$ its torque limit and $k_{p,j}$ its stiffness, and the simulator's implicit PD actuators track the targets $\mathbf{q}^\ast_t$.
The query head $g$ has 0.74\,M parameters.

\textbf{Base recipe.}
The fixed policy of the encoder studies (\cref{tab:memory,fig:encoder_scaling,tab:supp_variants}) follows a simpler base recipe: it reads $\hat\Af$ at every lookup instead of in touchdown patches, updates the policy once per iteration and has no gait-symmetry term.
We fixed this policy before the final recipe, and every encoder in these studies is scored with it, so their success (90.3\% for our encoder in \cref{tab:memory}) is comparable among themselves but lower than that of \sole in \cref{tab:bench} (95.0\%), whose policy trains with the final recipe and its own encoder.

\textbf{Ablation rows.}
Each row of \cref{tab:hold_ablation} adds one part to the row above.
The labels in training add the affordance termination and the potential field.
The touchdown patch adds the heights and their uncertainty $\sigma$ around each foot's touchdown, and with them the learning-rate decay of \sole.
The affordance-supervised encoder trains the encoder's affordance head while the policy still reads only heights, and the last row lets the policy read $\hat\Af$.

\textbf{Training.}
\Cref{tab:supp_train} lists the training settings.
Besides the rewards in the table, penalties act on tilt, vertical and roll-pitch velocity, action rate, joint limits, torques, upper-body and hip posture, foot slip, swing-foot clearance, feet closer than 0.14\,m, a low pelvis and stepping while commanded to stand.
Gait symmetry: at each imagined touchdown while walking straight, a penalty of $0.3\,(1 - e^{-(\Delta/0.08\,\mathrm{m})^2})$ acts on the difference $\Delta$ between this foot's lead over the other and the other foot's last lead, on flat, rough, sloped, rubble and stair tiles.
Affordance penalty (the potential field of \cref{sec:policy}): per standing foot and second, $-\mathrm{clamp}((2-\ell)/8,\,0,\,1)$, with $\ell$ the label model's logit at the foot on the true terrain (blurred by 2\,cm).
It is zero above $\Af^\star \approx 0.88$, where the policy chooses its footholds freely, and as a hinge on the logit it keeps a gradient on ground that the label model already rates as unsafe, down to $\Af^\star \approx 0.0025$, where it saturates.
Episodes end when the pelvis drops below 0.3\,m above the ground, the robot tilts beyond $70^\circ$ or falls into a pit, after 20\,s, and, in training only, at the affordance termination of \cref{sec:policy} (threshold 0.2 until iteration 2\,k, rising to 0.5 by iteration 10\,k).

\begin{table}[t]
  \centering\footnotesize\setlength{\tabcolsep}{4pt}
  \begin{tabular}{@{}lp{0.55\linewidth}@{}}
  \toprule
  Robots & 8192 \\
  Transitions per iteration & 2.5 per robot \\
  Iterations & 26\,k, 7.7\,h on one RTX PRO 6000 (heights only: 7.5\,h) \\
  Dynamics model & MLP, 9.2\,M parameters, predicts state increments, fitted on 8-step windows \\
  Policy updates per iteration & 2, through 32 imagined steps (0.64\,s) \\
  Critic & privileged, fitted with TD($\lambda$) \\
  \midrule
  Velocity tracking & $+2$ per second \\
  Yaw-rate tracking & $+1$ per second \\
  Alive & $+0.25$ per second \\
  Standing on low affordance & $-1$ per foot and second, a hinge on the label model's logit \\
  \midrule
  Joint stiffness, damping & ${\times}0.85$--$1.15$, ${\times}0.8$--$1.2$ \\
  Torso mass, center of mass & $-1$ to $+3$\,kg, $\pm2.5$--5\,cm \\
  Actuator delay & 0, 20 or 40\,ms per episode \\
  Pushes & up to 200\,N every 3--8\,s \\
  Friction & 0.3--1.2 \\
  \bottomrule
  \end{tabular}
  \caption{\textbf{Training settings} of \sole.}
  \label{tab:supp_train}
\end{table}

\textbf{Model-based training on terrain.}
The dynamics model of \cref{sec:policy} reads the terrain as the clearances of the sole points, knees and shins and the pelvis height over a grid of terrain points.
We read them from the true terrain at each imagined pose interpolated over the same triangles that the simulator collides with, so the heights match the collision surface and are differentiable, and the gradients of the rewards, contacts, terminations and the affordance penalty reach the actions through these lookups.
A deterministic model cannot predict random pushes, so the randomized dynamics parameters and the pushes are inputs of the dynamics model, and 30\% of the imagined rollouts receive a push of up to 200\,N, from which the policy learns to recover through the model.

\end{document}